\documentclass[11pt]{article}

\usepackage[final]{acl}

\usepackage{times}
\usepackage{latexsym}

\usepackage[T1]{fontenc}

\usepackage[utf8]{inputenc}

\usepackage{microtype}

\usepackage{inconsolata}

\usepackage{graphicx}
\graphicspath{{latex/}}
\usepackage{booktabs}
\usepackage{subcaption}
\usepackage{xspace}
\usepackage{amssymb}
\usepackage{amsmath}
\usepackage{comment}
\newcommand{\rparagraph}[1]{\vspace{1.4mm}\noindent\textbf{#1.}}

\newcommand{\sparagraph}[1]{\vspace{0.0mm}\noindent\textbf{#1.}}

\newcommand{\globalalpha}{global $\alpha$\xspace}
\newcommand{\Globalalpha}{Global $\alpha$\xspace}
\newcommand{\tokenalpha}{token $\alpha$\xspace}
\newcommand{\Tokenalpha}{Token $\alpha$\xspace}
\newcommand{\topkred}{top-$k$ reduction\xspace}
\newcommand{\Topkred}{Top-$k$ reduction\xspace}

\newcommand{\circn}[1]{\textbf{\textcircled{\scriptsize{#1}}}}

\title{Watch Your Norms: On Test-Time Expert Reduction in Multilingual MoEs}

\author{Benedikt Ebing and Goran Glava\v{s} \\
  University of W\"{u}rzburg \\ Center for Artificial Intelligence and Data Science (CAIDAS) \\
  \texttt{\{benedikt.ebing, goran.glavas\}@uni-wuerzburg.de} \\}

\begin{document}
\maketitle
\begin{abstract}
Test-time expert reduction (\topkred) is a popular way to cut inference cost in Mixture-of-Experts (MoE) language models, avoiding the expensive model retraining. Existing work, however, analyzes the effects of \topkred almost exclusively on English benchmarks. In this work, we provide the first systematic multilingual study of test-time \topkred across three contemporary MoE models, 100 languages, and 5 downstream tasks. We show that down to 75\% of retained experts, the models degrade gracefully, but overall retention collapses sharply at low $k$ and widens a structural \emph{multilingual gap}: low-resource languages degrade much faster than high-resource ones. We trace the gap to a renormalization-induced norm overshoot in the MoE block, where the renormalization over the surviving expert weights inflates the MoE contribution to the residual stream. This inflation harms low-resource languages disproportionately due to their smaller residual norms. As a remedy, we propose two training-free and latency-free interventions: (i) a grid-searched global scalar to rescale the representations output by the MoE layer (\globalalpha) and (ii) a parameter-free per-token correction (\tokenalpha) of expert weights derived from the routing. The proposed interventions substantially improve overall retention and reduce the multilingual gap. 
\end{abstract}

\section{Introduction}
Mixture-of-Experts (MoE) has become a standard mechanism for scaling Transformer-based language models, replacing dense feed-forward layers with a set of small expert networks and a gating function that activates only the top-$k$ experts per token \citep{shazeer2017outrageously, lepikhin2020gshard, fedus2022switch}. This sparse activation pattern decouples the total parameter count of a model from actual per-token compute, enabling the training and deployment of ever larger MoE models \citep{jiang2024mixtral, liu2024deepseek, yang2025qwen3}.
However, the large cumulative number of activated experts across layers and tokens remains a critical latency bottleneck at inference time, particularly in resource-constrained deployment scenarios. A growing line of work addresses this bottleneck through test-time expert reduction (\topkred): reducing the number of activated experts per token without retraining the model \citep{lu2024not, zhong2024adapmoe, chitty2025lexi, liu2026alloc}. Because these methods operate at test-time and require only lightweight calibration, they are appealing for practical deployment.

\begin{figure}[t]
\centering
\includegraphics{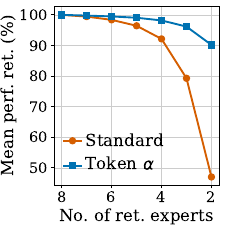}\hfill
\includegraphics{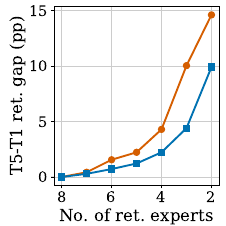}
\caption{\Topkred on Qwen3.5-35B-A3B. \textbf{Left}: \textit{mean performance retention} as the number of activated experts is reduced from $k{=}8$; \textbf{Right}: \textit{retention gap} as the difference in mean retention between the high-resource (T5) and low-resource languages (T1), over the same axis. Standard \topkred (orange) collapses retention and widens the multilingual gap; our \emph{\tokenalpha} intervention (blue) substantially mitigates both.}
\label{fig:teaser}
\vspace{-1em}
\end{figure}

Existing work analyzes \topkred almost exclusively through the lens of English benchmarks, leaving open the question of how it affects the multilingual capabilities of MoE models. This question is orthogonal to the methodological refinements that distinguish recent reduction methods---whether $k$ is allocated adaptively across layers \citep{zhong2024adapmoe, chitty2025lexi} or across tokens \citep{lu2024not, liu2026alloc}. To isolate the effect of reducing $k$ itself from the confound of \emph{which} experts an adaptive scheme selects, we focus on uniform \topkred, and study how a model's multilingual behavior responds to a reduced activation budget.

We analyze three recent multilingual MoE models---Qwen3-30B-A3B \citep{yang2025qwen3}, Qwen3.5-35B-A3B \citep{qwen3.5}, and Gemma4-26B-A4B \citep{gemmateam2026gemma4technicalreport}---across 100 typologically diverse languages covering a spectrum from high- to low-resource. Figure~\ref{fig:teaser} previews our findings for Qwen3.5: as the activation budget is reduced, the mean retention---the proportion of performance on downstream tasks that is retained w.r.t the full activation budget (i.e., $k = 8$)---collapses, and the gap in mean retention (i.e., relative performance retention) between high- and low-resource languages (T5 and T1, respectively) sharply widens, reaching 14.6pp for $k = 2$. Put simply, a larger reduction of the activation budget not only drastically reduces the performance for all languages, but does more so (i.e., disproportionately) for low-resource languages. 
We observe a similar pattern, with varying strength, across all three models, indicating a structural rather than model-specific phenomenon. We refer to this widening as the \emph{multilingual retention gap}.

Our further analysis reveals that, even at full $k$, the magnitude of the MoE block output relative to the residual stream is larger for low-resource languages than for high-resource ones. We then show that \topkred further amplifies this imbalance, because the models renormalize the expert weights over the surviving experts, inflating the contribution of the MoE output relative to the residual. 
The resulting norm imbalance between the MoE block output and the residual stream drives both the overall performance degradation under reduction and the disproportionate performance collapse for lower-resource languages.

Building on this diagnosis, we propose two complementary inference-time interventions that rescale the MoE block's output before it is added to the residual stream: (i) a grid-searched \emph{\globalalpha}, as a simple yet strong baseline that finds an optimal scalar for uniformly rescaling the MoE-layer output for all tokens, and (ii) a parameter-free, per-token \emph{\tokenalpha}, a token-specific renormalization strategy that stems directly from the routing-level diagnosis. Both are training-free, add no latency, and are orthogonal to the choice of the reduction method. As shown in Figure \ref{fig:teaser}, they substantially improve overall retention (from 47.0\% to 90.2\% at two retained experts) and approximately halve the multilingual gap for every $k$ (e.g., from 10.0pp to 4.4pp at $k = 3$ retained experts). We further observe that even non-renormalizing models exhibit a small but consistent norm sensitivity at aggressive expert reduction, but in the opposite direction (\emph{undershoot}), which the same scalar correction recovers.

\rparagraph{Contributions} \circn{1} We present the first systematic multilingual evaluation of MoE models under \topkred, covering 100 languages, three massively multilingual MoE models, and five tasks.
\circn{2} We identify the cause of the resulting multilingual gap: a pre-existing imbalance between the MoE and residual-stream norms is amplified by the renormalization over the surviving experts, with the amplification disproportionately affecting low-resource languages.
\circn{3} We propose two training-free and latency-free interventions as a remedy: (i) a grid-searched global (i.e., model-level) scalar---tuned on a small amount of general-purpose text data---for rescaling the MoE outputs and (ii) a parameter-free per-token correction derived from the routing weights. Both interventions substantially close the multilingual gap and improve overall performance retention under \topkred. Furthermore, we provide evidence that the proposed interventions are useful beyond MoE architectures evaluated in the main body of the paper.

\section{Related Work}
\sparagraph{Test-time top-$k$ reduction} 
Due to increasing training and inference costs of large-scale MoEs, a range of inexpensive test-time methods evolved for reducing the number of expert activations in pretrained MoEs \textit{without gradient updates}. These approaches operate at the token level, the layer level, or both. 
At the token level, NAEE \citep{lu2024not} performs dynamic expert skipping in Mixtral. The second expert (in top-$2$ routing) is skipped whenever its gating weight falls below a threshold, calibrated for each layer on a small held-out set.
AdapMoE \citep{zhong2024adapmoe} replaces the fixed top-$k$ with a sensitivity-aware gate whose offline-calibrated threshold accounts for the heterogeneous robustness of early versus late layers.
At the layer level, LExI \citep{chitty2025lexi} observes that expert redundancy varies significantly with depth and casts per-layer top-$k$ allocation as a data-free evolutionary search over a Frobenius-norm perturbation proxy, assigning more experts to high-sensitivity layers under a fixed global activation budget.
Bridging the two levels, Alloc-MoE \citep{liu2026alloc} formalizes the number of activations as an expert activation budget and coordinates layer-level and token-level allocation: a dynamic-programming pass over sensitivity profiles (Alloc-L) determines per-layer budgets, and a within-layer redistribution stage (Alloc-T) reallocates activations toward tokens with less concentrated routing distributions. 
All four approaches represent pure test-time interventions (i.e., they do not require any gradient updates) and require only lightweight calibration, making them directly applicable to any publicly released MoE checkpoint. However, the effectiveness of all four approaches is only evaluated on English benchmarks. 

Our work is orthogonal on two axes: we study \emph{multilingual} MoEs and the effect of expert reduction on performance across languages, irrespective of the expert reduction method. We thus resort to a \emph{uniform} test-time \topkred and characterize the impact of weight renormalization under expert reduction as a distinct cause of degradation.

\rparagraph{Norm Analysis in Language Models}
Activation magnitudes in dense language models have been analyzed along several axes, including outlier dimensions within hidden states \citep{timkey-van-schijndel-2021-bark, kovaleva-etal-2021-bert, dettmers2022gpt3} and outlier tokens that produce massive activations \citep{sun2024massive, yu2024super}.
A norm ratio between the layer output and the residual has long been used as an indicator of pretraining instability; widely adopted approaches like batch or layer normalization have been introduced to control the growth of the residual norm with depth \citep{ioffe2015batch, wang2024deepnet, vaswani2017attention, kim2025peri}.
In the MoE landscape, \citet{lo-etal-2025-closer} measure per-expert output norms and relate them to routing scores. They, however, (i) do not consider the aggregated MoE block's contribution to the residual, (ii) carry out the analysis only for English, and (iii) do not propose any inference-time interventions to remedy the inflated norms. 
No prior work measures the magnitude of the MoE block outputs \textit{relative} to the residual stream, nor establishes connections between a norm imbalance and multilingual performance under expert reduction pressure.

\section{Preliminaries}
\label{sec:preliminaries}

\sparagraph{MoE Block}
We consider MoE models that replace the dense feed-forward block of a transformer with a sparse mixture of size $k$ over $m$ experts $\{E_i\}_{i=1}^{m}$.
At any layer, a token representation $x \in \mathbb{R}^d$ is fed through a learned router $g : \mathbb{R}^d \to \mathbb{R}^m$ followed by a softmax over all $m$ experts that assigns a gate weight $w_i(x)$ to each expert:
%
    $w_i(x) = \mathit{softmax}\left(g(x)\right)_i$.
%
Next, for each token, a set of top-$k$ experts with the largest gate weights is selected, $\mathcal{S}_k(x) = \mathrm{top}_k\bigl(\{w_i(x)\}_{i=1}^{m}\bigr)$, followed by $\ell_1$ renormalization so that the selected gate weights constitute a probability distribution:

{
\small
\begin{equation}
\label{eq:first}
    \tilde{w}_i(x) = \frac{w_i(x)}{\sum_{j \in \mathcal{S}_k(x)} w_j(x)}, \hspace{0.5em} i \in \mathcal{S}_k(x).
\end{equation}
}

\noindent The output of the MoE block is finally the gate-weighted sum of the outputs of selected experts:

{
\small
\begin{equation}
\label{eq:second}
    \mathrm{MoE}(x) = \hspace{-0.5em} \sum_{i \in \mathcal{S}_k(x)} \hspace{-0.5em} \tilde{w}_i(x) \cdot E_i(x).
\end{equation}
}
\noindent Throughout the paper, $k$ denotes the number of experts the model was trained to activate per token.

We observe that recent MoE releases such as Qwen3~\citep{yang2025qwen3}, Qwen3.5~\citep{qwen3.5}, Gemma4~\citep{gemmateam2026gemma4technicalreport}, and GPT-OSS~\citep{agarwal2025gpt} consistently apply some form of \textit{gate-weight renormalization} over the selected experts, either as an explicit $\ell_1$ normalization over the top-$k$ subset as above, or, equivalently, as a softmax applied to the top-$k$ largest gate weights (e.g., in GPT-OSS). 
We suspect that this design choice is motivated by training stability: with renormalization, the expert weights do not need to absorb scale variation produced by the raw gate scores, since the gate distribution always sums to one over the active set. Other variants exist (e.g., no renormalization, as in Olmoe~\citep{muennighoff2025olmoe} or DeepSeek-v2 \cite{liu2024deepseek}; see Appendix~\ref{app:moe_variants} for more details).

\rparagraph{Top-$k$ Reduction}
\textit{\Topkred} is a parameter-free inference-time intervention that activates only the top-$r$ experts per token, with $r{<}k$.
We replace the top-$k$ set $\mathcal{S}_k(x)$ with $\mathcal{S}_r(x) = \mathrm{top}_r\bigl(\{w_i(x)\}_{i=1}^{m}\bigr)$, the $r$ experts with the highest gate weights.
Under \emph{standard} \topkred, the surviving experts flow through the 
very same gate-normalization pipeline, with $\ell_1$ renormalization now applied over the reduced set, i.e., with $r$ and $\mathcal{S}_r$ instead of $k$ and $\mathcal{S}_k$, respectively, in Eqs.\,\eqref{eq:first} and \eqref{eq:second}. 
%
%
%
\noindent In what follows, we show that this renormalization over surviving $r$ experts---rather than the reduction in the number of experts itself---is responsible for the negative effects from Figure \ref{fig:teaser}.  
\section{Analysis}

\subsection{Experimental Details}
\begin{table*}[t]
\centering
\small
\setlength{\tabcolsep}{5.8pt}
\renewcommand{\arraystretch}{0.9}
\begin{tabular}{lccccccccccccccc}
\toprule
& \multicolumn{5}{c}{\textbf{Qwen3-30B-A3B}} & \multicolumn{5}{c}{\textbf{Gemma4-26B-A4B}} & \multicolumn{5}{c}{\textbf{Qwen3.5-35B-A3B}} \\
\cmidrule(lr){2-6} \cmidrule(lr){7-11} \cmidrule(lr){12-16}
\textbf{Tier} & $r{=}8$ & $r{=}6$ & Ret$_6$ & $r{=}5$ & Ret$_5$ & $r{=}8$ & $r{=}6$ & Ret$_6$ & $r{=}5$ & Ret$_5$ & $r{=}8$ & $r{=}6$ & Ret$_6$ & $r{=}5$ & Ret$_5$ \\
\midrule
\textbf{T5} & 78.5 & 77.4 & 98.6 & 75.5 & 96.1 & 76.2 & 75.3 & 98.9 & 74.1 & 97.2 & 82.9 & 82.1 & 99.1 & 81.0 & 97.7 \\
\textbf{T4} & 78.6 & 76.7 & 97.6 & 73.5 & 93.5 & 76.1 & 74.9 & 98.4 & 73.5 & 96.5 & 83.8 & 82.9 & 99.0 & 82.0 & 97.9 \\
\textbf{T3} & 78.2 & 75.2 & 96.2 & 71.9 & 92.0 & 75.1 & 73.7 & 98.1 & 72.0 & 95.8 & 84.1 & 83.0 & 98.7 & 81.6 & 97.0 \\
\textbf{T2} & 66.8 & 64.5 & 96.8 & 60.0 & 90.1 & 59.9 & 58.2 & 97.3 & 56.5 & 94.4 & 70.8 & 69.2 & 97.7 & 67.6 & 95.2 \\
\textbf{T1} & 72.6 & 69.3 & 95.4 & 64.5 & 88.8 & 61.3 & 59.3 & 96.9 & 57.7 & 94.1 & 71.6 & 70.0 & 97.6 & 68.6 & 95.7 \\
\midrule
\textbf{Avg} & 75.8 & 73.3 & 96.6 & 69.7 & 91.8 & 68.0 & 66.4 & 97.6 & 64.8 & 95.2 & 77.3 & 76.0 & 98.2 & 74.7 & 96.5 \\
\bottomrule
\end{tabular}
\caption{Mean task performance at $r{=}k{=}8$ (full), $r{=}6$, and $r{=}5$, with retentions Ret$_6$, Ret$_5$ (\%). Averaged across Belebele, GlobalMMLU, XCOPA, XStoryCloze. Per-language mean across available tasks, then mean across languages within tier. Qwen3 is restricted to its 73 supported languages.}
\label{tab:main}
\end{table*}
We analyze and evaluate three massively multilingual MoE models: Qwen3 (30B-A3B) \cite{yang2025qwen3}, Qwen3.5 (35B-A3B) \cite{qwen3.5}, and Gemma4 (26B-A4B) \cite{gemmateam2026gemma4technicalreport}, using the \texttt{base} version of each. For all three models, $k{=}8$.
We evaluate them on a total of 100 languages, across five tasks: Belebele \cite{bandarkar-etal-2024-belebele}, GlobalMMLU \cite{singh-etal-2025-global}, XCOPA \cite{ponti-etal-2020-xcopa}, XStoryCloze \cite{lin-etal-2022-shot}, and x2en translation on Flores+ \cite{nllb-24}.\footnote{We restrict the translation evaluation to x2en to avoid performance flooring effects associated with the generation of low-resource languages, i.e., that models cannot degrade further. Flooring performance dilutes the retention analysis.}
We perform zero-shot evaluation on all tasks by gradually reducing the number of active experts from the default of $r = k = 8$ down to $r = 2$. Unless otherwise specified, we report average performance across all tasks and languages. 
We report two primary measures: (1) the absolute drop in average performance w.r.t $r{=}k{=}8$ and the relative retained average performance, i.e., the ratio of performance for a given $r$ divided by the performance with $r{=}k{=}8$.

To analyze trends across resource levels, we cluster the evaluation languages into five tiers,  following \citet{joshi-etal-2020-state}, with T5 containing the highest-resource languages and T1 the lowest-resource ones. For cross-tier comparisons, we limit the evaluation to Belebele and Flores+, the only tasks that cover all evaluation languages; we do this to avoid confounding in the tier averages from per-task language availability.
We restrict the evaluation of Qwen3 to its 73 supported languages (out of the 100 covered by our evaluation). Qwen3.5 supports all our evaluation languages; Gemma4 is declared to support 200 languages, but we could not find their list: we assume that it supports all of our evaluation languages.
We provide full details on the evaluation protocol in Appendix~\ref{app:experimental_details}.

\subsection{Multilingual Evaluation}
\begin{figure*}[t]
\centering
\begin{subfigure}[t]{0.48\textwidth}
    \centering
    \includegraphics[width=\linewidth]{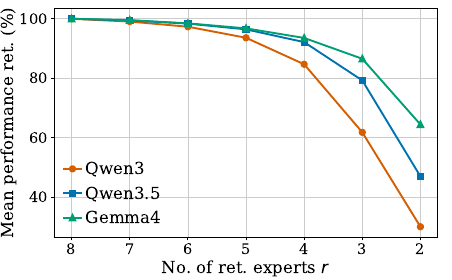}
    \caption{}
    \label{fig:retention_a}
\end{subfigure}\hfill
\begin{subfigure}[t]{0.48\textwidth}
    \centering
    \includegraphics[width=\linewidth]{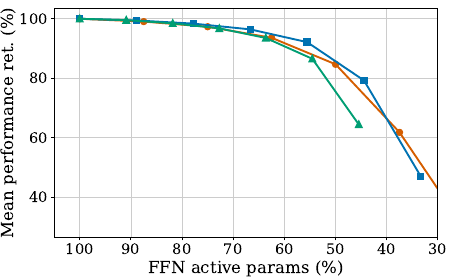}
    \caption{}
    \label{fig:retention_b}
\end{subfigure}
\vspace{-0.5em}
\caption{Mean performance retention across the three MoE models as a function of (a) the number $r$ of retained top-$k$ experts and (b) the fraction of active parameters of the FFN layer (including any shared experts).}
\label{fig:retention}
\vspace{-0.5em}
\end{figure*}

\sparagraph{Retention Behavior}
Table \ref{tab:main} summarizes the results of our multilingual evaluation. Qwen3.5 shows the best average performance, followed by Qwen3 and Gemma4. The performance ranking reflects the total number of parameters of the evaluated models. Note that Table \ref{tab:main} does not allow for cross-tier comparisons, but only for cross-model and cross-$k$ comparisons. This is because different tasks cover different language sets. For all three models, we observe robust performance across tasks and languages down to $r{=}6$ (and even $r{=}5$ for Qwen3.5 and Gemma4), retaining more than 95\% of the original performance (i.e., performance with $r{=}k{=}8$).
As $r{=}6$ corresponds to dropping roughly 25\% of the sparsely activated experts, this result indicates that MoEs tolerate a moderate reduction of their sparse compute at inference time without major degradation, presumably because the remaining dense computation---attention, residual MLP, and any shared expert---carries the bulk of the signal.
However, retaining $r{=}6$ does not yield the same active-\textit{parameter} reduction across models, and consequently not the same inference speed-up. The rate of parameter reduction depends not only on the chosen $r$, but also on the size of shared components that are always active and thus unaffected by the \topkred.

We display the retained performance as (a) a function of $k$ and (b) fraction of the active FFN parameters in Figures~\ref{fig:retention}a and~\ref{fig:retention}b, respectively.
All models degrade sharply once fewer than 5 experts are activated.
Qwen3.5 and Gemma4 retain moderate performance even at low $r$, whereas Qwen3 degrades more sharply. We hypothesize that this is because Qwen3 has no shared expert and therefore relies more heavily on the sparsely activated experts.
Furthermore, Gemma4 degrades most gracefully as a function of $r$ (Figure~\ref{fig:retention}a), but Qwen3.5 degrades most gracefully as a function of active-parameter fraction (Figure~\ref{fig:retention}b). This is because of Gemma4's large shared expert, which is three times the size of its sparsely activated experts and keeps Gemma4's active-parameter floor high regardless of $r$.
Regarding the inference speedup---the practically relevant axis---Qwen3.5 is the most reduction-friendly architecture, owing to its \emph{small} shared expert: a large shared expert (Gemma4) limits the achievable FLOPs savings because it dominates the active-parameter budget, whereas the absence of a shared expert (Qwen3) collapses the performance for a reduced sparse path ($r{<}k$).

\begin{figure}[t]
\centering
\includegraphics[width=\columnwidth]{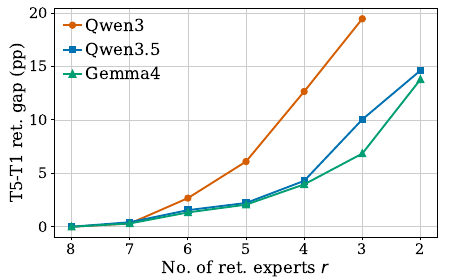}
\caption{High- to low-resource (T5--T1) multilingual retention gap (pp) across the three MoE models as a function of the number $r$ of retained top-$k$ experts.}
\label{fig:gap_vs_k}
\vspace{-1em}
\end{figure}

\rparagraph{Multilingual Retention Gap}
In addition to the steep degradation at low $k$, we observe a widening performance retention gap between high- and low-resource languages as $r$ decreases, which we refer to as the \textit{multilingual retention gap}.
We show the multilingual retention gap between the high-resource (T5) and the low-resource languages (T1) as a function of $r$ in Figure~\ref{fig:gap_vs_k}.\footnote{We show the complementary view of multilingual retention gap against the percentage of retained active parameters of the FFN in Appendix~\ref{app:active_fraction}.}.
The results closely mirror the overall retention trends from Figure \ref{fig:retention}: Gemma4 widens the gap the least as a function of $r$, Qwen3.5 widens the gap the least as a function of active-parameter fraction, and Qwen3---which lacks a shared expert---exhibits the largest multilingual gap on both axes. We omit $r=2$ for Qwen3 because the overall model performance completely collapses. At near-random performance levels for all languages, none of them has ``anything left to lose'', so the gap is close to $0$. This prevents a meaningful cross-language analysis. We observe a (much) softer version of the same effect for Qwen3.5, where at $r=2$ the gap somewhat deviates from the overall trajectory observed for $k>2$ as some languages hit floor performance.

\rparagraph{Source of Degradation}
\begin{table}[t]
\centering
\small
\setlength{\tabcolsep}{7pt}
\renewcommand{\arraystretch}{0.9}
\begin{tabular}{lccccc}
\toprule
\textbf{Model} & \textbf{T5} & \textbf{T4} & \textbf{T3} & \textbf{T2} & \textbf{T1} \\
\midrule
\multicolumn{6}{c}{\emph{Cosine Similarity ($r{=}k{=}8$ vs.\ $r{=}4$)}} \\
\midrule
Qwen3 & 0.770 & 0.759 & 0.756 & 0.771 & 0.772 \\
Qwen3.5 & 0.809 & 0.796 & 0.785 & 0.767 & 0.772 \\
Gemma4 & 0.911 & 0.907 & 0.903 & 0.902 & 0.904 \\
\midrule
\multicolumn{6}{c}{\emph{MoE/Residual Norm Ratio ($r{=}k{=}8$)}} \\
\midrule
Qwen3 & 0.131 & 0.150 & 0.158 & 0.159 & 0.163 \\
Qwen3.5 & 0.183 & 0.201 & 0.207 & 0.216 & 0.214 \\
Gemma4 & 0.064 & 0.064 & 0.064 & 0.068 & 0.066 \\
\bottomrule
\end{tabular}
\caption{Evidence of a language-tier-dependent source of degradation. \emph{Top:} mean cosine similarity between full ($r{=}k{=}8$) and reduced ($r{=}4$) MoE block outputs. \emph{Bottom:} MoE-to-residual norm ratio at $r{=}k{=}8$.}
\label{tab:source_of_degradation}
\vspace{-0.7em}
\end{table}
To understand the source of the performance degradation, we analyze the retained direction of the MoE block outputs when reducing from $r{=}k{=}8$ to $r{=}4$ experts.
We compute the average per-token cosine similarity across language tiers between the full top-$k$ and reduced top-$r$ outputs across all layers, and report the results in the top half of Table~\ref{tab:source_of_degradation}.
While Qwen3.5 and Gemma4 exhibit a largely consistent decrease in similarity as we move from higher- to lower-resource language tiers, the same does not hold for Qwen3; yet Qwen3 is the model with the largest multilingual retention gap (see Figure \ref{fig:gap_vs_k}). This implies that the multilingual retention gap cannot be solely attributed to a divergence in the direction between the full top-$k$ and reduced top-$r$ outputs.

We therefore turn to the magnitudes of the signals involved (i.e., $L_2$ norms of MoE outputs) and report, in the bottom half of Table~\ref{tab:source_of_degradation}, the per-tier MoE-to-residual $L_2$-norm ratio at $k{=}8$---a quantity that, to the best of our knowledge, has not yet been examined in prior magnitude analyses of MoE models~\citep{sun2024massive, lo-etal-2025-closer}.
The MoE-to-residual norm ratio displays a language-tier-dependent trend: it largely consistently grows from high- to low-resource tiers for all three MoE models: the cause for this trend is the generally smaller residual-stream norms of lower-resource languages.
As a consequence, the relative MoE contribution is substantially larger for low(er)-resource languages: from T5 to T1, it increases by roughly 24\% for Qwen3, 17\% for Qwen3.5, and only 3\% for Gemma4---mirroring the order of models by size of their multilingual gaps. We interpret this as follows: low-resource languages have a smaller residual buffer to absorb the directional shift introduced by expert reduction and therefore disproportionately suffer from it.
\begin{figure}[t]
\centering
\includegraphics[width=\columnwidth]{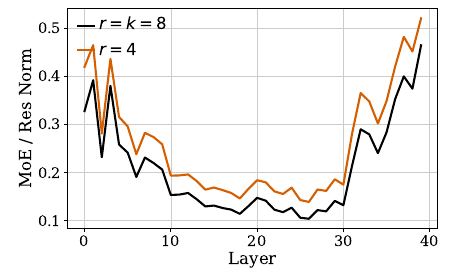}
\caption{Per-layer MoE-to-residual norm ratio for Qwen3.5, comparing the reference $r{=}k{=}8$ to the renormalized output after reducing to $r{=}4$, averaged across 100 languages. Across all layers, \topkred overshoots the reference ratio, amplifying the relative MoE contribution to the residual stream.}
\label{fig:moe_residual_overshoot}
\vspace{-1em}
\end{figure}

Finally, we examine how this magnitude imbalance interacts with \topkred itself.
Figure \ref{fig:moe_residual_overshoot} compares the per-layer MoE-to-residual $L_2-$norm ratio at the reference $r{=}k{=}8$ to the same ratio after renormalization at $r{=}4$ reduction.
We observe that, for all three models and the vast majority of layers, the reduced ($r{=}4$) MoE-to-residual ratio \textit{overshoots} the reference one ($r{=}k{=}8$). This means that \topkred systematically amplifies the MoE component's relative contribution w.r.t the residual stream (we provide the corresponding plots for Qwen3 and Gemma4 in Appendix~\ref{app:moe_overshoot_other}).
This overshoot is a direct consequence of the gate-weight renormalization in the MoE module (Section \ref{sec:preliminaries}), which redistributes the full probability mass (after softmax) among the surviving experts, thereby inflating their effective contributions. 
Prior work on analyzing the design dimensions of MoE models \cite{lu2024not, chitty2025lexi} did not deliberately examine this renormalization as an important design dimension.
The top-$r$ MoE output is already a noisy approximation of the top-$k$ output (see the top half of Table~\ref{tab:source_of_degradation});  the norm overshoot (relative to the residual) thus inflates this already noisier signal.
The norm overshoot is the connection between the magnitude change and directional damage: it amplifies the directional perturbation introduced by \topkred. The amplified noisy signal then propagates through the residual stream.
Representations of low-resource languages, which inherently exhibit lower residual norms, are most affected by this amplification; consequently, these languages have the lowest performance retention under inference-time top-$k$ reduction. 

\section{Intervention}
\label{sec:intervention}
\begin{figure*}[t]
\centering
\begin{subfigure}[t]{0.48\textwidth}
    \centering
    \includegraphics[width=\linewidth]{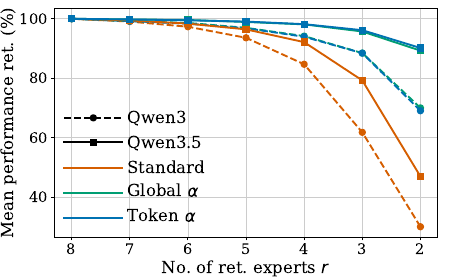}
    \caption{}
    \label{fig:intervention_retention_l1}
\end{subfigure}\hfill
\begin{subfigure}[t]{0.48\textwidth}
    \centering
    \includegraphics[width=\linewidth]{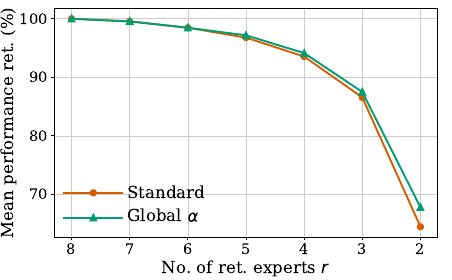}
    \caption{}
    \label{fig:intervention_retention_rmsnorm}
\end{subfigure}
\vspace{-0.5em}
\caption{Mean retention as a function of $r$ under standard \topkred, the \globalalpha, and \tokenalpha, grouped by post-$\ell_1$ normalization scheme: (a) $\ell_1$-normalized (Qwen3, Qwen3.5); (b) $\ell_1$-normalized + RMSNorm (Gemma4).}
\label{fig:intervention_retention}
\vspace{-0.5em}
\end{figure*}

Our analysis suggests that controlling the norms of MoE block outputs is crucial for mitigating performance loss under aggressive test-time \topkred. 
Accordingly, we introduce two interventions that rescale the top-$r$ MoE contribution so as to restore the cosine similarity between the top-$k$ and top-$r$ MoE outputs: 
(1) \emph{\globalalpha}, a naive baseline that grid-searches for a model-level optimal scalar for rescaling, and \emph{\tokenalpha}, a principled, per-token correction, directly informed by our analysis.

\rparagraph{\Globalalpha}
As a baseline, we rescale all top-$r$ MoE contributions (i.e., model-level, for all tokens and across all layers) with a single global scalar $\alpha$, found via grid search. The point at which $\alpha$ is applied depends on the exact MoE architecture. In models that add the $\ell_1$-weighted expert sum directly to the residual stream or shared expert output (Qwen3 and Qwen3.5), $\alpha$ multiplies the output of the MoE block. 
In models that apply an additional normalization between the $\ell_1$ step and the residual (shared expert) addition---such as Gemma4, which inserts an RMSNorm layer \cite{zhang2019root}---the scaling must be applied \emph{after} that normalization, since otherwise the correction is rescaled and washed away. The two variants can be unified as follows:

\vspace{-1em}
\begin{equation}
\small    \mathrm{MoE}_r^{\,\alpha}(x) \;=\; \alpha \cdot \mathrm{Norm}\!\left(\mathrm{MoE}_r(x)\right),
\end{equation}
%
\noindent where $\mathrm{Norm}(\cdot)$ denotes the architecture-specific post-$\ell_1$ normalization, i.e., RMSNorm for Gemma4 and an identity function for Qwen3 and Qwen3.5.

We choose $\alpha$ that maximizes the median cosine similarity between the top-$k$ and top-$r$ MoE outputs, after their addition to the residual stream, pooled across all tokens, layers, and validation languages. 
For the validation set, we randomly take sentences from Flores+, $10$ for each of our 100 evaluation languages. 
We grid-search $\alpha$ with the step $0.05$ over $\alpha \in [0.25, 1.0]$.

\rparagraph{\Tokenalpha}
Under standard \topkred, the gate-weights of surviving experts are divided by the smaller mass $\sum_{j \in \mathcal{S}_r(x)} w_j(x)$ rather than by the training-time mass $\sum_{j \in \mathcal{S}_k(x)} w_j(x)$.
This suggests a principled per-token correction: rescale $\mathrm{MoE}_r(x)$ by the ratio of these two masses, directly undoing the token-specific inflation. We set

\vspace{-0.5em}
\begin{equation}
\small    \alpha^{\,\mathrm{token}}(x) \;=\; \frac{\sum_{j \in \mathcal{S}_r(x)} w_j(x)}{\sum_{j \in \mathcal{S}_k(x)} w_j(x)},
\end{equation}
and apply it at the same point as \globalalpha. Note that this is equivalent to retaining the training-time $\ell_1$ renormalization (over the top-$k$ set) but zeroing out the gate-weight contributions of experts not in $\mathcal{S}_r(x)$. \noindent \Tokenalpha has three practical advantages.
First, the top-$k$ sum in the denominator can be computed at virtually \emph{no additional cost} during routing.
Second, the resulting rescaling is token-, layer-, and language-adaptive by design: the top-$k$ sum is computed per input token, each layer has its own router (and its own gate-weight sum), and the activated experts vary with the input language. Third, it eliminates the hyperparameter $\alpha$ and the validation step needed to tune it.

\rparagraph{Overall Retention Results}
\begin{table}[t]
\centering
\small
\setlength{\tabcolsep}{1.8pt}
\renewcommand{\arraystretch}{0.9}
\begin{tabular}{l cc cc cc}
\toprule
& \multicolumn{2}{c}{\textbf{Qwen3}} & \multicolumn{2}{c}{\textbf{Qwen3.5}} & \multicolumn{2}{c}{\textbf{Gemma4}} \\
\cmidrule(lr){2-3} \cmidrule(lr){4-5} \cmidrule(lr){6-7}
\textbf{r} & global $\alpha$ & token $\alpha$ & global $\alpha$ & token $\alpha$ & global $\alpha$ & token $\alpha$ \\
\midrule
7 & 0.95 & 0.94 & 0.95 & 0.92 & 1.00 & 0.93 \\
6 & 0.85 & 0.86 & 0.85 & 0.84 & 1.00 & 0.86 \\
5 & 0.80 & 0.78 & 0.80 & 0.75 & 0.95 & 0.77 \\
4 & 0.70 & 0.69 & 0.70 & 0.65 & 0.95 & 0.67 \\
3 & 0.60 & 0.57 & 0.60 & 0.54 & 0.95 & 0.55 \\
2 & 0.50 & 0.44 & 0.50 & 0.40 & 0.90 & 0.41 \\
\bottomrule
\end{tabular}
\caption{Global\,vs.\,token $\alpha$ for different $r$. For \tokenalpha, we report the median of $\alpha^{\,\mathrm{token}}(x)$.}
\label{tab:alpha_values}
\vspace{-1em}
\end{table}
Figure~\ref{fig:intervention_retention} shows the overall mean retention with our interventions.
For Qwen3 (Qwen3.5) both interventions substantially close the retention gap opened by standard \topkred, and the gains grow sharply as $r$ decreases.
At $r{=}4$, standard \topkred drops to $84.7\%$ ($92.2\%$), while the interventions recover to $94.2\%$ ($98.1\%$) with \globalalpha and $94.0\%$ ($98.2\%$) with \tokenalpha.
At $r{=}2$ standard \topkred collapses to $30.1\%$ on Qwen3 ($47.0\%$ on Qwen3.5); our interventions more than double these numbers: \globalalpha recovers to $70.0\%$ ($89.3\%$), and \tokenalpha to $69.1\%$ ($90.2\%$).
\Tokenalpha tracks \globalalpha closely at every $r$, showing that the more principled per-token correction yields the same benefits, without the additional cost of tuning the rescaling scalar.
We provide further evidence for the practical equivalence of \tokenalpha and \globalalpha in Table \ref{tab:alpha_values}: the median per-token $\alpha^{\,\mathrm{token}}(x)$ tracks the grid-searched \globalalpha closely, and the median cosine similarity between the full top-$k$ and reduced top-$r$ MoE block outputs is nearly identical for both interventions. 
Surprisingly, despite its flexibility, \tokenalpha does not yield a performance advantage over the single scalar \globalalpha. This questions the suggestions from prior work \citep{li-etal-2023-adaptive-gating, liu2026alloc} that MoE routing offers an exploitable token-level gate-weight spread under \topkred.

For Gemma4, \globalalpha follows the same trend as for Qwen3 and Qwen3.5---growing retention improvements over standard \topkred with the decrease in $r$---but these are markedly smaller in magnitude: at $r{=}2$, retention improves from $64.5\%$ to $67.8\%$ ($+3.3$\,pp); at $r{=}4$, from $93.5\%$ to $94.1\%$ ($+0.6$\,pp). The selected $\alpha$ ranges from $0.90$ at $r{=}2$ to $1.00$ at $r{\geq}6$. It is because this MoE---due to the integrated RMSNorm---was trained to rely almost exclusively on direction; the small but consistent improvements from our interventions at aggressive reductions confirm the value of magnitude correction. \Tokenalpha, however, is destructive for Gemma4, because the correction is too aggressive given the architecture's pervasive RMSNorm, which trains the model to operate on near-unit-norm vectors.

\rparagraph{Multilingual Gap Results}
\begin{figure}[t]
\centering
\includegraphics[width=\columnwidth]{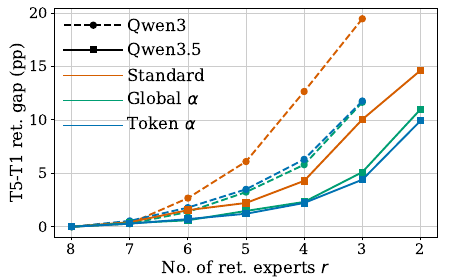}
\caption{High- to low-resource (T5--T1) multilingual retention gap (pp) under standard \topkred, \globalalpha, and \tokenalpha, for Qwen3 and Qwen3.5.}
\label{fig:intervention_gap}
\vspace{-1em}
\end{figure}
Beyond overall retention, both interventions substantially reduce the multilingual gap, as shown in Figure~\ref{fig:intervention_gap} for Qwen3 and Qwen3.5; 
we provide the corresponding plot for Gemma4 in Appendix~\ref{app:gap_gemma4}.
The pattern mirrors that of overall retention: both interventions approximately halve the gap at every $r$, with the growth of absolute reduction as $r$ decreases. For Qwen3 (Qwen3.5), the gap shrinks from $19.5$pp ($10.0$pp) under standard top-$k$ to $11.7$pp ($5.1$pp) under \globalalpha and $11.8$pp ($4.4$pp) under \tokenalpha at $r{=}3$.
For Gemma4, the behavior mirrors that for overall retention: the gain under \globalalpha is consistent, but comparably small in magnitude. 

\rparagraph{Other Multilingual MoEs}
We analyze three contemporary MoE families (Qwen3, Qwen3.5, Gemma4) that share an explicit gate-weight renormalization step, the same number of top-$k$ experts ($k{=}8$) and a large total number of experts (128 for Gemma4 and Qwen3, 256 for Qwen3.5), but the diagnosis and the proposed interventions apply to a broader set of MoE models. 
In Appendix~\ref{app:generalization}, we provide evidence that our intervention improves \topkred for other $\ell_1$-renormalizing architectures (e.g., Mixtral~\citep{jiang2024mixtral} with top-$2$ routing and $8$ experts) as well as for alternative renormalization schemes such as GPT-OSS's softmax-over-top-$k$ \citep{agarwal2025gpt}.
Surprisingly, we show that even non-renormalizing architectures show a norm sensitivity at aggressive \topkred. For Olmoe~\citep{muennighoff2025olmoe}, we observe the opposite phenomenon for small $r$: the MoE contribution to the residual stream \emph{undershoots} the training-time magnitude rather than overshooting it, and \globalalpha with $\alpha{>}1$ yields consistent improvements. The size of these gains is comparable to Gemma4's: small but consistent across $r$, confirming that the underlying mechanism---a mismatch between training-time and test-time MoE magnitudes---generalizes beyond the renormalizing MoE architectures. %

\section{Conclusion}
This work offers the first systematic study of test-time \topkred in multilingual MoE language models, evaluating three MoEs across 100 languages and 5 tasks. We first reveal that \topkred induces a structural \emph{multilingual gap}: low-resource languages collapse earlier than high-resource ones. 
We then trace this gap to a renormalization-induced norm overshoot inside the MoE block: the increased norms of surviving experts inflate the MoE contribution to the residual stream; this disproportionately affects low-resource languages with inherently smaller residual norms. Building on this diagnosis, we introduce two training- and latency-free interventions: a grid-searched global scalar (\globalalpha) and a per-token correction (\tokenalpha) derived directly from the routing weights. Both substantially recover performance and reduce the multilingual gap. 
We recommend \tokenalpha for MoEs that add the renormalized expert sum directly to the residual stream, and \globalalpha otherwise.
\section*{Limitations}
Most of our analysis relies on the relative retained downstream performance under \topkred compared to the performance at the full top-$k$, evaluated across a broad range of languages with varying resource levels.
Such an analysis inherently requires models and tasks that produce a meaningful performance gradient across languages, particularly for low-resource ones: a model that reaches near-random performance on a language cannot degrade further, which dilutes the analysis.
Both the models and the tasks that meet this requirement are limited; this is especially the case for open-ended generative tasks beyond translation.

On the model side, the MoE variants we evaluate already represent the strongest multilingual capabilities available to date, with Qwen3---a model with a stronger multilingual focus than comparable contenders such as GPT-OSS or Phi3.5---being just multilingual enough to expose the required gradient.

On the task side, the multilingual gap analysis requires that the tasks support all languages equally, or that the language set is reduced to the intersection of languages covered by the evaluated tasks. This is a prerequisite for cross-tier comparisons: otherwise, a task with high retained performance that covers only a subset of the language tiers confounds the analysis. We observed exactly this behavior when including XCOPA and XStoryCloze, which both retain gracefully and predominantly cover high-resource languages. Including them in the multilingual gap analysis substantially lifted the high-resource (T5) retention, suggesting both a larger multilingual gap and a stronger intervention effect (i.e., there was less to correct for T5, while T1 remained unchanged). We therefore deliberately omit these two tasks from the gap analysis for the soundness of our conclusions. Appendix~\ref{app:gap_robustness} further reports how the gap behaves when additionally including GlobalMMLU and restricting the languages to the intersection of the three tasks (Belebele, GlobalMMLU, and translation), resulting in only 39 languages skewed towards higher resource levels.

Furthermore, for generative tasks, our evaluation is limited to translation. Evaluating a broader set of open-ended generative tasks could further characterize the downstream impact of \topkred in the multilingual setting.

Lastly, we evaluate the \texttt{base} version of each model. We acknowledge that the post-trained counterparts of the evaluated models could respond differently to \topkred. We do, however, provide evidence that the impact of this choice on our conclusions is limited: GPT-OSS~\citep{agarwal2025gpt}, which we evaluate on English Belebele in Appendix~\ref{app:generalization}, is a post-trained model, and it exhibits both the renormalization-induced norm overshoot and its mitigation under our intervention.
\section*{Acknowledgments}
Computational resources were provided by the German AI
Service Center WestAI and Julia~2. Julia~2 was funded by the DFG as a ``Forschungsgroßgerät nach Art.~91b GG'' under grant INST 93/1145-1 FUGG.

\bibliography{latex/custom, latex/anthology-1, latex/anthology-2}

\appendix

\section{Experimental Details}
\label{app:experimental_details}

\paragraph{Models.} We evaluate the \texttt{base} version of each model: Qwen3 (Apache 2.0)~\citep{yang2025qwen3}, Qwen3.5 (Apache 2.0)~\citep{qwen3.5}, and Gemma4 (Apache 2.0)~\citep{gemmateam2026gemma4technicalreport}. All models and datasets are loaded through Hugging Face Transformers~\citep{wolf-etal-2020-transformers} (Apache 2.0). Non-translation tasks are evaluated through lm-evaluation-harness~\citep{eval-harness} (MIT).

\paragraph{Tasks.} We use five multilingual benchmarks under zero-shot prompting. Belebele~\citep{bandarkar-etal-2024-belebele} (CC BY-SA 4.0) provides 900 multiple-choice reading-comprehension questions per language. GlobalMMLU~\citep{singh-etal-2025-global} (Apache 2.0) provides 14 000 multi-subject multiple-choice questions per language. XCOPA~\citep{ponti-etal-2020-xcopa} (CC BY 4.0) provides 500 causal-commonsense items per language. XStoryCloze~\citep{lin-etal-2022-shot} (CC BY-SA 4.0) provides 1 511 items per language. Flores+~\citep{nllb-24} (CC BY-SA 4.0) provides 1 024 parallel sentences per language in its devtest split; we evaluate x2en (translation into English) to avoid floor effects on low-resource targets. We report accuracy on all tasks except translation, where we report chrF.

\paragraph{Translation sampling.} To reduce GPU cost, we evaluate Flores+ on a random sample of $200$ sentence pairs per language rather than the full 1 024-sentence devtest. We verified that the 200-sentence sample yields chrF scores approximately matching those on the full set; for the purpose of analyzing per-tier gradients, the difference is negligible in favor of the substantial reduction in GPU compute.

\paragraph{Reduction sweep and tiering.} We sweep the number of activated experts $r \in \{2, 3, 4, 5, 6, 8\}$ for all models. Multilingual evaluation covers up to 100 languages depending on per-task availability; Qwen3 is restricted to its 73 officially supported languages. For the cross-tier (T5--T1) analyses, we limit to Belebele and translation to avoid confounding from per-task language availability. Tier assignments follow~\citet{joshi-etal-2020-state}.

\paragraph{Compute.} All evaluations are run on NVIDIA H100 GPUs. We estimate the total compute for the full experimental sweep at $\sim$4{,}000 GPU hours.

\section{MoE Architectural Variants}
\label{app:moe_variants}

\begin{table*}[t]
\centering
\small
\setlength{\tabcolsep}{7pt}
\begin{tabular}{lccccccc}
\toprule
 & \textbf{Qwen3} & \textbf{Qwen3.5} & \textbf{Gemma4} & \textbf{Mixtral} & \textbf{DS-V2-Lite} & \textbf{GPT-OSS} & \textbf{Olmoe} \\
\midrule
Total params & 30B & 35B & 26B & 47B & 16B & 21B & 7B \\
Active params & 3B & 3B & 4B & 13B & 2.4B & 3.6B & 1.3B \\
Vocab size & 151 936 & 248 320 & 262 144 & 32 000 & 102 400 & 201 088 & 50 304 \\
Layers & 48 & 40 & 30 & 32 & 27 & 24 & 16 \\
\# total experts & 128 & 256 & 128 & 8 & 64 & 32 & 64 \\
\# active experts & 8 & 8 & 8 & 2 & 6 & 4 & 8 \\
Shared expert ($\times$ active) & --- & $1\times$ & $3\times$ & --- & $2\times$ & --- & --- \\
Renormalization & $\ell_1$ & $\ell_1$ & $\ell_1$+RMSNorm & $\ell_1$ & none & softmax-$k$ & none \\
\bottomrule
\end{tabular}
\caption{Architectural properties of the MoE models considered. The shared-expert row reports the total intermediate size of shared experts as a multiple of a single routed expert's intermediate size (\textemdash{} indicates no shared expert). ``softmax-$k$'' denotes a softmax restricted to the top-$k$ subset.}
\label{tab:moe_variants}
\end{table*}

We summarize how the architectures referenced in Section~\ref{sec:preliminaries} differ along the gate-weight renormalization axis. Table~\ref{tab:moe_variants} reports the architectural properties of the three main-body MoE models. 

\rparagraph{$\ell_1$ renormalization over the top-$k$ subset} Mixtral~\citep{jiang2024mixtral} (8 experts, top-$2$ routing), Qwen3~\citep{yang2025qwen3}, Qwen3.5~\citep{qwen3.5}, and Gemma4~\citep{gemmateam2026gemma4technicalreport} all renormalize the gate weights over the active set. Gemma4 additionally applies an RMSNorm after the $\ell_1$ step, making the block output near-magnitude-invariant by construction. 

\rparagraph{Softmax restricted to the top-$k$ subset} GPT-OSS~\citep{agarwal2025gpt} computes the softmax only over the top-$k$ logits, which is functionally equivalent to $\ell_1$ renormalization of a softmax over all experts. 

\rparagraph{No renormalization.} Olmoe~\citep{muennighoff2025olmoe} and DeepSeek-v2~\citep{liu2024deepseek} apply the raw (non-renormalized) gate weights to the selected experts; the gate distribution does not sum to one over the active set. We include DeepSeek-v2 as an example; we do not evaluate it.

\section{$\alpha$ Grid Search}
\label{app:alpha_search}

The selection criterion follows Section~\ref{sec:intervention}: for each candidate $\alpha$, we pool the per-token cosine similarities between the full top-$k$ and the rescaled top-$r$ hidden state \emph{after} the MoE output has been added to the residual stream, across all tokens, all MoE layers, and all $100$ validation languages, and take the median of that pool. The selected $\alpha$ is the value that maximizes this pooled median, and is applied uniformly across all layers, tokens, and languages at inference. We adopt the after-residual measurement point because it is the only point that is architecture-agnostic across the $\ell_1$-only (Qwen3, Qwen3.5) and $\ell_1$+RMSNorm (Gemma4) variants; we verified that, for the $\ell_1$-only models, measuring at the MoE block output, after the shared-expert sum, or after the residual yields essentially the same \globalalpha. The selected values are reported in Table~\ref{tab:alpha_values}.

\section{Multilingual Gap (Active-Parameters)}
\label{app:active_fraction}

\begin{figure}[h!]
\centering
\includegraphics[width=\columnwidth]{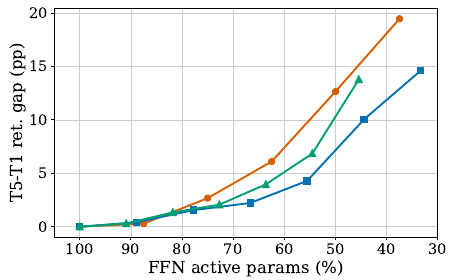}
\caption{High- to low-resource (T5--T1) multilingual retention gap (pp) as a function of the FFN active-parameter fraction considering shared experts.}
\label{fig:gap_vs_active}
\end{figure}

Figure~\ref{fig:gap_vs_active} reports the T5--T1 multilingual retention gap as a function of the FFN active-parameter fraction considering shared experts, complementing the gap-vs-$k$ view in Figure~\ref{fig:gap_vs_k}. Under this axis, Qwen3.5's small shared expert achieves the smallest gap per active parameter.

\section{Norm Ratio for Qwen3 and Gemma4}
\label{app:moe_overshoot_other}

\begin{figure}[h!]
\centering
\includegraphics[width=\columnwidth]{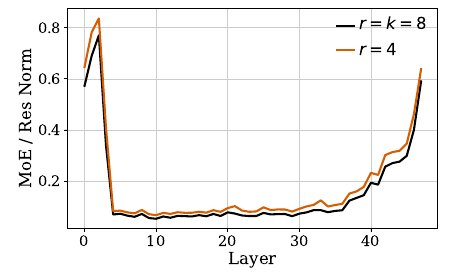}
\caption{Per-layer MoE-to-residual norm ratio for Qwen3, comparing the reference $r{=}k{=}8$ to the renormalized output after reducing to $r{=}4$, averaged across 100 languages.}
\label{fig:moe_residual_overshoot_qwen3}
\end{figure}

\begin{figure}[h!]
\centering
\includegraphics[width=\columnwidth]{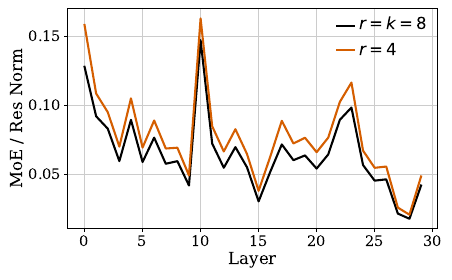}
\caption{Per-layer MoE-to-residual norm ratio for Gemma4, comparing the reference $r{=}k{=}8$ to the renormalized output after reducing to $r{=}4$, averaged across 100 languages.}
\label{fig:moe_residual_overshoot_gemma4}
\vspace{-1em}
\end{figure}

Figures~\ref{fig:moe_residual_overshoot_qwen3} and~\ref{fig:moe_residual_overshoot_gemma4} show the per-layer MoE-to-residual norm ratio for Qwen3 and Gemma4, respectively, complementing the main-body view for Qwen3.5 in Figure~\ref{fig:moe_residual_overshoot}. Both models exhibit the same overshoot pattern under \topkred. We point out that for Gemma4 the overshoot is erased by the RMSNorm that follows the renormalization, explaining the model's weaker sensitivity to renormalization.


\section{Source of Degradation: Per-Layer Details}
\label{app:source_of_degradation_details}

We describe the metric aggregation used for Table~\ref{tab:source_of_degradation} and Figures~\ref{fig:moe_residual_overshoot},~\ref{fig:moe_residual_overshoot_qwen3}, and~\ref{fig:moe_residual_overshoot_gemma4}. All quantities are computed on the full Flores+ dev set across all $100$ languages. For both the cosine similarity (top half of Table~\ref{tab:source_of_degradation}) and the MoE-to-residual norm ratio (bottom half), the aggregation proceeds in three stages: (i) for each (language, layer) pair, we take the mean over all tokens; (ii) for each language, we take the mean over all MoE layers; (iii) for each resource tier, we take the mean over the languages in that tier. The cosine similarities compare the full top-$k{=}8$ MoE block output against the renormalized top-$k{=}4$ output. The MoE/residual norm ratio is computed at $k{=}8$. The per-layer MoE/residual overshoot figures (Figures~\ref{fig:moe_residual_overshoot},~\ref{fig:moe_residual_overshoot_qwen3}, and~\ref{fig:moe_residual_overshoot_gemma4}) follow the same per-(language, layer) token mean as (i), but in step (iii) we average across all $100$ languages rather than per tier.

\begin{table}[h!]
\centering
\small
\setlength{\tabcolsep}{5pt}
\begin{tabular}{lcccccc}
\toprule
 & \multicolumn{2}{c}{\textbf{Qwen3}} & \multicolumn{2}{c}{\textbf{Qwen3.5}} & \multicolumn{2}{c}{\textbf{Gemma4}} \\
\cmidrule(lr){2-3} \cmidrule(lr){4-5} \cmidrule(lr){6-7}
$\mathbf{r}$ & Ratio & Over. & Ratio & Over. & Ratio & Over. \\
\midrule
8 (ref) & 0.157 & 1.000 & 0.208 & 1.000 & 0.065 & 1.000 \\
\midrule
7 & 0.162 & 1.031 & 0.217 & 1.044 & 0.067 & 1.027 \\
6 & 0.167 & 1.068 & 0.228 & 1.096 & 0.069 & 1.063 \\
5 & 0.175 & 1.116 & 0.241 & 1.160 & 0.073 & 1.112 \\
4 & 0.185 & 1.178 & 0.258 & 1.242 & 0.077 & 1.183 \\
3 & 0.198 & 1.265 & 0.281 & 1.352 & 0.084 & 1.291 \\
2 & 0.219 & 1.397 & 0.314 & 1.511 & 0.097 & 1.479 \\
\bottomrule
\end{tabular}
\caption{Per-$r$ MoE-to-residual norm ratio and overshoot factor by model. The \textit{Ratio} column is the mean MoE-to-residual norm ratio under \topkred, averaged per (language, layer), then over layers within each language, then over all $100$ languages. The \textit{Overshoot} column reports the same quantity normalized by the reference at $r{=}k{=}8$.}
\label{tab:norm_overshoot_k}
\end{table}

\section{Multilingual Gap for Gemma4}
\label{app:gap_gemma4}

\begin{figure}[h!]
\centering
\includegraphics[width=\columnwidth]{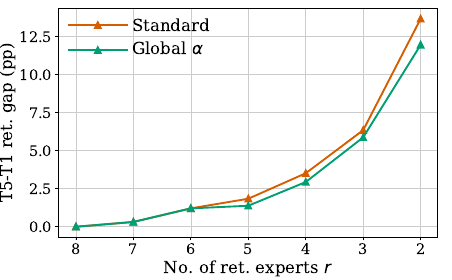}
\caption{High- to low-resource (T5--T1) multilingual retention gap (pp) as a function of $r$ for Gemma4 under \topkred and \globalalpha.}
\label{fig:intervention_gap_gemma4}
\end{figure}

Figure~\ref{fig:intervention_gap_gemma4} shows the T5--T1 multilingual retention gap on Gemma4 under \topkred and the \globalalpha intervention, complementing the main-body view for Qwen3 and Qwen3.5 in Figure~\ref{fig:intervention_gap}. The gap reduction is smaller than for the $\ell_1$-only architectures, consistent with the smaller retention gains observed for Gemma4 (Section~\ref{sec:intervention}).

\section{Robustness of Multilingual Gap}
\label{app:gap_robustness}

The multilingual gap analysis in the main body uses Belebele and translation because those are the only two tasks that cover all $100$ evaluated languages. To check that the gap and its reduction under our interventions are not artifacts of that particular task selection, we additionally include GlobalMMLU---restricting the language pool to the $39$ languages supported by all three tasks. We point out that these 39 languages are generally higher resourced. Table~\ref{tab:gap_3task_intersection} reports the T5$-$T1 retention gap on this 39-language pool. The gap reduction under \globalalpha and \tokenalpha is smaller than on the full 100-language pool, as expected given the higher-resource skew, but the qualitative pattern persists: standard top-$k$ reduction widens the gap as $k$ decreases, and both interventions reduce it at lower $k$ on every model.

\begin{table}[h!]
\centering
\small
\setlength{\tabcolsep}{3pt}
\begin{tabular}{l ccc ccc cc}
\toprule
 & \multicolumn{3}{c}{\textbf{Qwen3}}
 & \multicolumn{3}{c}{\textbf{Qwen3.5}}
 & \multicolumn{2}{c}{\textbf{Gemma4}} \\
\cmidrule(lr){2-4} \cmidrule(lr){5-7} \cmidrule(lr){8-9}
\textbf{r}
 & Std & Glo $\alpha$ & Tok $\alpha$
 & Std & Glo $\alpha$ & Tok $\alpha$
 & Std & Glo $\alpha$ \\
\midrule
7 &  2.0 &  2.0 &  2.1 &  0.1 &  0.3 &  0.2 &  0.1 &  0.1 \\
6 &  4.1 &  3.4 &  3.7 &  1.0 &  0.7 &  0.5 &  1.2 &  1.2 \\
5 &  7.7 &  4.7 &  4.9 &  2.1 &  1.1 &  1.0 &  1.9 &  0.8 \\
4 & 13.3 &  7.5 &  8.7 &  4.3 &  2.1 &  2.0 &  3.0 &  3.0 \\
3 & 17.6 & 13.1 & 13.4 & 10.4 &  4.8 &  4.1 &  5.5 &  5.3 \\
2 &  --  &  --  &  --  & 15.8 & 10.2 &  8.9 & 10.2 &  9.2 \\
\bottomrule
\end{tabular}
\caption{High- to low-resource (T5--T1) retention gap (pp) on Belebele, Translation and GlobalMMLU (39 languages). Qwen3 at $r{=}2$ is omitted because \topkred collapses for that model.}
\label{tab:gap_3task_intersection}
\end{table}

\section{Results for Mixtral, GPT-OSS, Olmoe}
\label{app:generalization}

We provide additional evidence that the diagnosis and the proposed correction generalize beyond the three models analyzed in the main body. We evaluate three additional models with different MoE properties (Table~\ref{tab:moe_variants}): Mixtral~\citep{jiang2024mixtral} (explicit $\ell_1$ renormalization over the top-2 subset), GPT-OSS~\citep{agarwal2025gpt} (softmax restricted to the top-4 subset), and Olmoe~\citep{muennighoff2025olmoe} (no renormalization). We limit the evaluation to Belebele English.

\paragraph{Renormalizing Architectures} Mixtral and GPT-OSS exhibit the same renormalization-induced norm overshoot as Qwen3.5, Qwen3, and Gemma4 (Tables~\ref{tab:mixtral_belebele_eng} and~\ref{tab:gptoss_belebele_eng}): the MoE-to-residual norm ratio rises monotonically as $k$ decreases, reaching $1.08\times$ at $k{=}1$ for Mixtral and $1.20\times$ for GPT-OSS. Applying \tokenalpha retains accuracy better than standard \topkred, and the improvement grows with the overshoot: on Mixtral (GPT-OSS),\tokenalpha lifts retention from $78.9\%$ to $86.4\%$ at $k{=}1$ (from $14.8\%$ to $53.4\%$).

\begin{table}[h!]
\centering
\small
\setlength{\tabcolsep}{6pt}
\begin{tabular}{l cc cc cc}
\toprule
& \multicolumn{2}{c}{\textbf{Standard}} & \multicolumn{2}{c}{\textbf{Token $\alpha$}} & \textbf{MoE/Res} & \textbf{Over.} \\
\cmidrule(lr){2-3} \cmidrule(lr){4-5}
\textbf{r} & Abs & Ret & Abs & Ret & & \\
\midrule
2 & 74.9 & 100.0 &    - &     - & 0.167 & 1.000 \\
1 & 59.1 &  78.9 & 64.7 &  86.4 & 0.181 & 1.079 \\
\bottomrule
\end{tabular}
\caption{Mixtral on Belebele English across different values of $r$.}
\label{tab:mixtral_belebele_eng}
\end{table}

\begin{table}[h!]
\centering
\small
\setlength{\tabcolsep}{6pt}
\begin{tabular}{l cc cc cc}
\toprule
 & \multicolumn{2}{c}{\textbf{Standard}} & \multicolumn{2}{c}{\textbf{Token $\alpha$}} & \textbf{MoE/Res} & \textbf{Over.} \\
\cmidrule(lr){2-3} \cmidrule(lr){4-5}
\textbf{r} & Abs & Ret & Abs & Ret & & \\
\midrule
4 & 95.1 & 100.0 &    - &     - & 0.305 & 1.000 \\
3 & 94.4 &  99.3 & 94.1 &  98.9 & 0.310 & 1.017 \\
2 & 89.1 &  93.7 & 89.7 &  94.3 & 0.320 & 1.049 \\
1 & 14.1 &  14.8 & 50.8 &  53.4 & 0.366 & 1.200 \\
\bottomrule
\end{tabular}
\caption{GPT-OSS on Belebele English across different values of $r$.}
\label{tab:gptoss_belebele_eng}
\end{table}

\begin{table}[h!]
\centering
\small
\setlength{\tabcolsep}{4pt}
\begin{tabular}{l cc ccc cc}
\toprule
 & \multicolumn{2}{c}{\textbf{Standard}} & \multicolumn{3}{c}{\textbf{Global $\alpha$}} & \textbf{MoE/Res} & \textbf{Over.} \\
\cmidrule(lr){2-3} \cmidrule(lr){4-6}
\textbf{r} & Abs & Ret & $\alpha$ & Abs & Ret & & \\
\midrule
8 & 44.7 & 100.0 &    - &    - &     - & 0.319 & 1.000 \\
7 & 44.8 & 100.2 & 1.00 & 44.8 & 100.2 & 0.318 & 0.997 \\
6 & 44.2 &  99.0 & 1.00 & 44.2 &  99.0 & 0.317 & 0.992 \\
5 & 41.9 &  93.8 & 1.05 & 41.6 &  93.0 & 0.315 & 0.985 \\
4 & 40.2 &  90.0 & 1.05 & 40.3 &  90.3 & 0.312 & 0.978 \\
3 & 34.9 &  78.1 & 1.05 & 35.6 &  79.6 & 0.307 & 0.960 \\
2 & 28.3 &  63.4 & 1.20 & 29.1 &  65.2 & 0.292 & 0.915 \\
\bottomrule
\end{tabular}
\caption{Olmoe on Belebele English across different values of $r$.}
\label{tab:olmoe_belebele_eng}
\end{table}

\paragraph{Non-Renormalizing Architecture.} Olmoe shows the opposite pattern (Table~\ref{tab:olmoe_belebele_eng}): the MoE-to-residual norm ratio \emph{undershoots} reference, monotonically decreasing as $k$ decreases (down to $0.92\times$ at $r{=}2$). \Tokenalpha is not applicable here---without renormalization there is no inflation to undo and the ratio of routed masses is by construction $\le 1$, which would compound rather than counteract the undershoot. We therefore evaluate \globalalpha with the grid restricted to $\alpha \ge 1$. The gains are small but consistent across $k$, comparable in magnitude to those observed for Gemma4, consistent with our diagnosis that the renormalization-induced overshoot is the dominant lever and that non-renormalizing architectures are correspondingly less sensitive to magnitude correction.

\begin{table*}[t]
\section{Language Coverage}
\centering
\small
\setlength{\tabcolsep}{7.5pt}
\begin{tabular}{llccccccc}
\toprule
\textbf{Tier} & \textbf{Language} & \textbf{Qwen3} & \textbf{Qwen3.5} & \textbf{Belebele} & \textbf{Translation} & \textbf{GlobalMMLU} & \textbf{XCOPA} & \textbf{XStory} \\
\midrule
T5 & Arabic & x & x & x & x & x &  & x \\
T5 & Chinese (S.) & x & x & x & x & x & x & x \\
T5 & English & x & x & x &  & x &  & x \\
T5 & French & x & x & x & x & x &  &  \\
T5 & German & x & x & x & x & x &  &  \\
T5 & Japanese & x & x & x & x & x &  &  \\
T5 & Spanish & x & x & x & x &  &  & x \\
\bottomrule
\end{tabular}
\caption{Per-language coverage of the five evaluation tasks. The ``Qwen3'' and ``Qwen3.5'' columns mark each model's officially supported languages (73 for Qwen3, all 100 for Qwen3.5); the remaining columns mark per-task language availability (Belebele, FLORES Translation, GlobalMMLU, XCOPA, XStoryCloze). Part 1: tiers T5--T3.}
\label{tab:lang_coverage_a}
\end{table*}

\begin{table*}[t]
\centering
\small
\setlength{\tabcolsep}{7pt}
\begin{tabular}{llccccccc}
\toprule
\textbf{Tier} & \textbf{Language} & \textbf{Qwen3} & \textbf{Qwen3.5} & \textbf{Belebele} & \textbf{Translation} & \textbf{GlobalMMLU} & \textbf{XCOPA} & \textbf{XStory} \\
\midrule
T2 & Amharic &  & x & x & x & x &  &  \\
T2 & Haitian Creole & x & x & x & x &  & x &  \\
T2 & Hausa &  & x & x & x & x &  &  \\
T2 & Icelandic & x & x & x & x &  &  &  \\
T2 & Lao & x & x & x & x &  &  &  \\
T2 & Maltese & x & x & x & x &  &  &  \\
T2 & Marathi & x & x & x & x &  &  &  \\
\bottomrule
\end{tabular}
\caption{Per-language coverage of the five evaluation tasks. The ``Qwen3'' and ``Qwen3.5'' columns mark each model's officially supported languages (73 for Qwen3, all 100 for Qwen3.5); the remaining columns mark per-task language availability (Belebele, FLORES Translation, GlobalMMLU, XCOPA, XStoryCloze). Part 2: tiers T2--T1.}
\label{tab:lang_coverage_b}
\end{table*}

\begin{table*}[t]
\section{Detailed Results: Retention}
\centering
\footnotesize
\setlength{\tabcolsep}{2pt}
\begin{tabular}{lcccccccccccccccccc}
\toprule
 & \multicolumn{18}{c}{\textbf{Qwen3}} \\
\midrule
 & \multicolumn{6}{c}{Standard} & \multicolumn{6}{c}{Global $\alpha$} & \multicolumn{6}{c}{Token $\alpha$} \\
\cmidrule(lr){2-7} \cmidrule(lr){8-13} \cmidrule(lr){14-19}
\textbf{Tier/Language} & Ret$_7$ & Ret$_6$ & Ret$_5$ & Ret$_4$ & Ret$_3$ & Ret$_2$ & Ret$_7$ & Ret$_6$ & Ret$_5$ & Ret$_4$ & Ret$_3$ & Ret$_2$ & Ret$_7$ & Ret$_6$ & Ret$_5$ & Ret$_4$ & Ret$_3$ & Ret$_2$ \\
\midrule
\textbf{T5} & 99.6 & 98.9 & 96.8 & 91.6 & 74.5 & 36.9 & 99.7 & 99.5 & 98.6 & 97.0 & 94.1 & 83.9 & 99.7 & 99.5 & 98.6 & 97.1 & 94.1 & 84.2 \\
\quad English & 99.7 & 99.0 & 97.0 & 92.9 & 78.8 & 47.0 & 99.9 & 99.7 & 98.9 & 96.7 & 94.7 & 87.8 & 99.8 & 99.5 & 98.8 & 97.5 & 94.6 & 88.9 \\
\quad French & 99.5 & 99.0 & 97.1 & 90.4 & 72.8 & 29.4 & 99.5 & 99.8 & 98.6 & 97.9 & 95.5 & 83.5 & 99.3 & 99.6 & 98.7 & 98.1 & 95.0 & 84.9 \\
\quad German & 99.7 & 99.4 & 97.8 & 92.2 & 73.8 & 27.3 & 100.0 & 99.9 & 98.8 & 97.4 & 95.1 & 83.5 & 100.1 & 100.1 & 99.1 & 97.3 & 94.4 & 83.8 \\
\quad Chinese (S.) & 99.5 & 98.1 & 95.9 & 92.0 & 79.0 & 46.6 & 99.4 & 99.0 & 98.1 & 96.9 & 93.9 & 85.7 & 99.3 & 99.3 & 98.2 & 96.4 & 94.2 & 85.0 \\
\bottomrule
\end{tabular}
\caption{Retention (\%) at $r{=}7..2$ for Qwen3 under \topkred, \globalalpha, and \tokenalpha. Averaged across Belebele, GlobalMMLU, XCOPA, XStoryCloze, Translation. Per-language mean across available tasks, then mean across languages within tier. Qwen3 is restricted to its 73 supported languages. Part 1: tiers T5--T3.}
\label{tab:retention_5task_qwen3_a}
\end{table*}

\begin{table*}[t]
\centering
\footnotesize
\setlength{\tabcolsep}{2pt}
\begin{tabular}{lcccccccccccccccccc}
\toprule
 & \multicolumn{18}{c}{\textbf{Qwen3}} \\
\midrule
 & \multicolumn{6}{c}{Standard} & \multicolumn{6}{c}{Global $\alpha$} & \multicolumn{6}{c}{Token $\alpha$} \\
\cmidrule(lr){2-7} \cmidrule(lr){8-13} \cmidrule(lr){14-19}
\textbf{Tier/Language} & Ret$_7$ & Ret$_6$ & Ret$_5$ & Ret$_4$ & Ret$_3$ & Ret$_2$ & Ret$_7$ & Ret$_6$ & Ret$_5$ & Ret$_4$ & Ret$_3$ & Ret$_2$ & Ret$_7$ & Ret$_6$ & Ret$_5$ & Ret$_4$ & Ret$_3$ & Ret$_2$ \\
\midrule
\textbf{T2} & 99.5 & 97.2 & 92.0 & 81.0 & 57.0 & 34.4 & 99.1 & 98.2 & 96.0 & 91.3 & 83.7 & 62.8 & 99.3 & 97.8 & 95.0 & 90.4 & 82.9 & 62.1 \\
\quad Marathi & 98.8 & 95.8 & 91.5 & 80.8 & 52.8 & 25.7 & 99.7 & 98.0 & 96.5 & 91.9 & 84.9 & 61.5 & 99.1 & 97.4 & 95.2 & 91.1 & 83.8 & 60.8 \\
\quad Punjabi & 99.1 & 96.9 & 90.5 & 75.6 & 51.2 & 23.9 & 99.3 & 98.2 & 95.1 & 92.1 & 85.9 & 60.2 & 99.8 & 97.7 & 94.0 & 89.9 & 83.6 & 55.4 \\
\quad Icelandic & 99.2 & 97.0 & 92.9 & 82.0 & 54.4 & 27.1 & 97.8 & 98.7 & 96.4 & 91.7 & 82.9 & 61.8 & 98.0 & 98.1 & 94.9 & 90.5 & 81.4 & 65.6 \\
\quad Maltese & 100.1 & 96.7 & 91.1 & 79.4 & 54.2 & 27.3 & 99.5 & 97.9 & 95.3 & 90.4 & 80.0 & 59.3 & 100.4 & 97.7 & 94.2 & 88.4 & 80.4 & 55.4 \\
\bottomrule
\end{tabular}
\caption{Retention (\%) at $r{=}7..2$ for Qwen3 under \topkred, \globalalpha, and \tokenalpha. Averaged across Belebele, GlobalMMLU, XCOPA, XStoryCloze, Translation. Per-language mean across available tasks, then mean across languages within tier. Qwen3 is restricted to its 73 supported languages. Part 2: tiers T2--T1 and overall mean.}
\label{tab:retention_5task_qwen3_b}
\end{table*}

\begin{table*}[t]
\centering
\footnotesize
\setlength{\tabcolsep}{1.4pt}
\begin{tabular}{lcccccccccccccccccc}
\toprule
 & \multicolumn{18}{c}{\textbf{Qwen3.5}} \\
\midrule
 & \multicolumn{6}{c}{Standard} & \multicolumn{6}{c}{Global $\alpha$} & \multicolumn{6}{c}{Token $\alpha$} \\
\cmidrule(lr){2-7} \cmidrule(lr){8-13} \cmidrule(lr){14-19}
\textbf{Tier/Language} & Ret$_7$ & Ret$_6$ & Ret$_5$ & Ret$_4$ & Ret$_3$ & Ret$_2$ & Ret$_7$ & Ret$_6$ & Ret$_5$ & Ret$_4$ & Ret$_3$ & Ret$_2$ & Ret$_7$ & Ret$_6$ & Ret$_5$ & Ret$_4$ & Ret$_3$ & Ret$_2$ \\
\midrule
\textbf{T5} & 99.7 & 99.3 & 97.7 & 94.8 & 86.6 & 62.4 & 100.0 & 99.9 & 99.7 & 99.1 & 97.9 & 94.5 & 99.9 & 99.9 & 99.6 & 99.1 & 98.1 & 94.6 \\
\quad English & 99.7 & 99.2 & 98.3 & 96.9 & 91.7 & 75.9 & 99.8 & 99.8 & 99.7 & 99.4 & 98.6 & 96.5 & 100.1 & 99.9 & 99.6 & 99.3 & 98.6 & 96.6 \\
\quad German & 99.7 & 99.1 & 97.6 & 94.2 & 84.7 & 58.2 & 99.9 & 99.8 & 99.6 & 99.0 & 97.5 & 94.3 & 99.7 & 99.8 & 99.4 & 99.1 & 97.8 & 94.7 \\
\quad French & 99.4 & 99.2 & 98.3 & 96.3 & 87.3 & 59.6 & 99.6 & 99.7 & 99.7 & 99.4 & 98.7 & 95.8 & 99.9 & 99.7 & 99.9 & 99.5 & 98.7 & 95.6 \\
\quad Chinese (S.) & 99.7 & 99.7 & 98.3 & 94.6 & 87.4 & 68.3 & 100.2 & 99.8 & 99.6 & 98.8 & 97.5 & 94.8 & 99.9 & 99.8 & 99.6 & 98.9 & 98.4 & 95.5 \\
\bottomrule
\end{tabular}
\caption{Retention (\%) at $r{=}7..2$ for Qwen3.5 under \topkred, \globalalpha, and \tokenalpha. Averaged across Belebele, GlobalMMLU, XCOPA, XStoryCloze, Translation. Per-language mean across available tasks, then mean across languages within tier. Part 1: tiers T5--T3.}
\label{tab:retention_5task_qwen35_a}
\end{table*}

\begin{table*}[t]
\centering
\footnotesize
\setlength{\tabcolsep}{1.4pt}
\begin{tabular}{lcccccccccccccccccc}
\toprule
 & \multicolumn{18}{c}{\textbf{Qwen3.5}} \\
\midrule
 & \multicolumn{6}{c}{Standard} & \multicolumn{6}{c}{Global $\alpha$} & \multicolumn{6}{c}{Token $\alpha$} \\
\cmidrule(lr){2-7} \cmidrule(lr){8-13} \cmidrule(lr){14-19}
\textbf{Tier/Language} & Ret$_7$ & Ret$_6$ & Ret$_5$ & Ret$_4$ & Ret$_3$ & Ret$_2$ & Ret$_7$ & Ret$_6$ & Ret$_5$ & Ret$_4$ & Ret$_3$ & Ret$_2$ & Ret$_7$ & Ret$_6$ & Ret$_5$ & Ret$_4$ & Ret$_3$ & Ret$_2$ \\
\midrule
\textbf{T2} & 99.6 & 98.3 & 95.9 & 90.5 & 75.8 & 42.1 & 99.7 & 99.5 & 98.6 & 97.4 & 94.2 & 85.6 & 99.7 & 99.3 & 98.8 & 97.7 & 95.0 & 87.4 \\
\quad Maltese & 100.0 & 98.7 & 98.0 & 94.8 & 81.0 & 39.8 & 99.6 & 100.5 & 99.6 & 98.9 & 97.4 & 90.6 & 99.7 & 99.9 & 99.7 & 99.0 & 97.5 & 92.8 \\
\quad Icelandic & 100.3 & 98.8 & 98.8 & 94.2 & 82.3 & 40.1 & 101.1 & 100.5 & 100.3 & 99.9 & 97.7 & 92.3 & 100.5 & 100.3 & 100.9 & 100.0 & 98.5 & 94.4 \\
\quad Marathi & 99.7 & 98.7 & 97.8 & 94.2 & 81.4 & 41.8 & 100.6 & 100.0 & 100.3 & 99.5 & 97.1 & 92.1 & 100.3 & 99.9 & 100.0 & 99.0 & 96.7 & 92.3 \\
\quad Punjabi & 100.7 & 100.0 & 98.4 & 94.7 & 83.6 & 37.0 & 100.4 & 100.4 & 99.9 & 99.9 & 98.4 & 92.5 & 100.6 & 99.8 & 100.1 & 99.9 & 98.4 & 93.1 \\
\bottomrule
\end{tabular}
\caption{Retention (\%) at $r{=}7..2$ for Qwen3.5 under \topkred, \globalalpha, and \tokenalpha. Averaged across Belebele, GlobalMMLU, XCOPA, XStoryCloze, Translation. Per-language mean across available tasks, then mean across languages within tier. Part 2: tiers T2--T1 and overall mean.}
\label{tab:retention_5task_qwen35_b}
\end{table*}

\begin{table*}[t]
\centering
\small
\setlength{\tabcolsep}{7pt}
\begin{tabular}{lcccccccccccc}
\toprule
 & \multicolumn{12}{c}{\textbf{Gemma4}} \\
\midrule
 & \multicolumn{6}{c}{Standard} & \multicolumn{6}{c}{Global $\alpha$} \\
\cmidrule(lr){2-7} \cmidrule(lr){8-13}
\textbf{Tier/Language} & Ret$_7$ & Ret$_6$ & Ret$_5$ & Ret$_4$ & Ret$_3$ & Ret$_2$ & Ret$_7$ & Ret$_6$ & Ret$_5$ & Ret$_4$ & Ret$_3$ & Ret$_2$ \\
\midrule
\textbf{T5} & 99.7 & 99.2 & 97.9 & 95.7 & 90.4 & 73.2 & 99.7 & 99.2 & 97.9 & 95.9 & 90.9 & 75.2 \\
\quad English & 99.8 & 99.2 & 98.2 & 96.2 & 91.9 & 78.0 & 99.8 & 99.2 & 98.2 & 96.6 & 92.1 & 79.8 \\
\quad French & 99.5 & 99.1 & 97.0 & 95.2 & 90.9 & 72.3 & 99.5 & 99.1 & 97.6 & 95.5 & 91.0 & 74.3 \\
\quad Spanish & 100.0 & 99.4 & 99.1 & 97.3 & 91.5 & 78.6 & 100.0 & 99.4 & 98.9 & 96.4 & 92.4 & 79.6 \\
\quad German & 99.3 & 98.4 & 97.3 & 95.2 & 90.2 & 70.7 & 99.3 & 98.4 & 97.3 & 95.7 & 91.0 & 72.6 \\
\bottomrule
\end{tabular}
\caption{Retention (\%) at $r{=}7..2$ for Gemma4 under \topkred and \globalalpha. Averaged across Belebele, GlobalMMLU, XCOPA, XStoryCloze, Translation. Per-language mean across available tasks, then mean across languages within tier. Part 1: tiers T5--T3.}
\label{tab:retention_5task_gemma4_a}
\end{table*}

\begin{table*}[t]
\centering
\small
\setlength{\tabcolsep}{6pt}
\begin{tabular}{lcccccccccccc}
\toprule
 & \multicolumn{12}{c}{\textbf{Gemma4}} \\
\midrule
 & \multicolumn{6}{c}{Standard} & \multicolumn{6}{c}{Global $\alpha$} \\
\cmidrule(lr){2-7} \cmidrule(lr){8-13}
\textbf{Tier/Language} & Ret$_7$ & Ret$_6$ & Ret$_5$ & Ret$_4$ & Ret$_3$ & Ret$_2$ & Ret$_7$ & Ret$_6$ & Ret$_5$ & Ret$_4$ & Ret$_3$ & Ret$_2$ \\
\midrule
\textbf{T2} & 99.5 & 98.3 & 96.2 & 91.9 & 83.8 & 61.0 & 99.5 & 98.3 & 96.8 & 92.9 & 85.1 & 64.7 \\
\quad Maltese & 99.2 & 99.0 & 97.0 & 93.3 & 85.5 & 62.7 & 99.2 & 99.0 & 96.2 & 93.5 & 87.7 & 66.2 \\
\quad Icelandic & 98.8 & 97.1 & 96.8 & 94.3 & 89.3 & 68.8 & 98.8 & 97.1 & 96.3 & 94.2 & 88.8 & 71.2 \\
\quad Swahili & 99.2 & 98.3 & 96.7 & 94.2 & 88.2 & 71.8 & 99.2 & 98.3 & 97.1 & 94.9 & 88.1 & 74.0 \\
\quad Marathi & 100.3 & 99.3 & 98.5 & 95.6 & 87.8 & 58.1 & 100.3 & 99.3 & 99.4 & 96.4 & 88.2 & 66.8 \\
\bottomrule
\end{tabular}
\caption{Retention (\%) at $r{=}7..2$ for Gemma4 under \topkred and \globalalpha. Averaged across Belebele, GlobalMMLU, XCOPA, XStoryCloze, Translation. Per-language mean across available tasks, then mean across languages within tier. Part 2: tiers T2--T1 and overall mean.}
\label{tab:retention_5task_gemma4_b}
\end{table*}

\begin{table*}[t]
\section{Detailed Results: Multilingual Gap}
\centering
\footnotesize
\setlength{\tabcolsep}{2pt}
\begin{tabular}{lcccccccccccccccccc}
\toprule
 & \multicolumn{18}{c}{\textbf{Qwen3}} \\
\midrule
 & \multicolumn{6}{c}{Standard} & \multicolumn{6}{c}{Global $\alpha$} & \multicolumn{6}{c}{Token $\alpha$} \\
\cmidrule(lr){2-7} \cmidrule(lr){8-13} \cmidrule(lr){14-19}
\textbf{Tier/Language} & Ret$_7$ & Ret$_6$ & Ret$_5$ & Ret$_4$ & Ret$_3$ & Ret$_2$ & Ret$_7$ & Ret$_6$ & Ret$_5$ & Ret$_4$ & Ret$_3$ & Ret$_2$ & Ret$_7$ & Ret$_6$ & Ret$_5$ & Ret$_4$ & Ret$_3$ & Ret$_2$ \\
\midrule
\textbf{T5} & 99.5 & 98.9 & 97.0 & 91.7 & 71.4 & 24.6 & 99.8 & 99.7 & 99.0 & 97.8 & 95.9 & 86.3 & 99.8 & 99.6 & 98.9 & 97.9 & 95.7 & 88.1 \\
\quad English & 99.3 & 99.5 & 97.7 & 93.6 & 73.1 & 28.6 & 100.0 & 100.4 & 100.1 & 97.6 & 97.5 & 90.8 & 100.0 & 100.0 & 99.5 & 98.4 & 97.5 & 93.7 \\
\quad French & 99.3 & 99.0 & 97.6 & 91.5 & 75.6 & 26.1 & 99.3 & 100.0 & 98.9 & 98.9 & 97.4 & 87.8 & 99.2 & 99.8 & 99.2 & 99.3 & 96.8 & 90.3 \\
\quad German & 99.5 & 99.3 & 97.6 & 92.6 & 74.3 & 22.9 & 100.0 & 100.0 & 98.6 & 97.9 & 96.8 & 86.4 & 100.2 & 100.3 & 99.1 & 97.4 & 95.7 & 87.7 \\
\quad Arabic & 99.4 & 98.4 & 95.7 & 89.6 & 61.0 & 23.3 & 99.4 & 99.1 & 98.9 & 96.4 & 94.7 & 80.5 & 99.7 & 99.1 & 98.6 & 97.4 & 94.5 & 83.7 \\
\bottomrule
\end{tabular}
\caption{Retention (\%) at $r{=}7..2$ for Qwen3 under \topkred, \globalalpha, and \tokenalpha. Averaged across Belebele and Translation. Per-language mean across available tasks, then mean across languages within tier. Qwen3 is restricted to its 73 supported languages. Part 1: tiers T5--T3.}
\label{tab:retention_beltrans_qwen3_a}
\end{table*}

\begin{table*}[t]
\centering
\footnotesize
\setlength{\tabcolsep}{2pt}
\begin{tabular}{lcccccccccccccccccc}
\toprule
 & \multicolumn{18}{c}{\textbf{Qwen3}} \\
\midrule
 & \multicolumn{6}{c}{Standard} & \multicolumn{6}{c}{Global $\alpha$} & \multicolumn{6}{c}{Token $\alpha$} \\
\cmidrule(lr){2-7} \cmidrule(lr){8-13} \cmidrule(lr){14-19}
\textbf{Tier/Language} & Ret$_7$ & Ret$_6$ & Ret$_5$ & Ret$_4$ & Ret$_3$ & Ret$_2$ & Ret$_7$ & Ret$_6$ & Ret$_5$ & Ret$_4$ & Ret$_3$ & Ret$_2$ & Ret$_7$ & Ret$_6$ & Ret$_5$ & Ret$_4$ & Ret$_3$ & Ret$_2$ \\
\midrule
\textbf{T2} & 99.3 & 96.6 & 90.7 & 78.6 & 52.2 & 27.2 & 98.9 & 98.0 & 95.3 & 90.0 & 81.7 & 58.0 & 99.2 & 97.4 & 94.4 & 89.1 & 80.8 & 57.8 \\
\quad Marathi & 98.8 & 95.8 & 91.5 & 80.8 & 52.8 & 25.7 & 99.7 & 98.0 & 96.5 & 91.9 & 84.9 & 61.5 & 99.1 & 97.4 & 95.2 & 91.1 & 83.8 & 60.8 \\
\quad Punjabi & 99.1 & 96.9 & 90.5 & 75.6 & 51.2 & 23.9 & 99.3 & 98.2 & 95.1 & 92.1 & 85.9 & 60.2 & 99.8 & 97.7 & 94.0 & 89.9 & 83.6 & 55.4 \\
\quad Icelandic & 99.2 & 97.0 & 92.9 & 82.0 & 54.4 & 27.1 & 97.8 & 98.7 & 96.4 & 91.7 & 82.9 & 61.8 & 98.0 & 98.1 & 94.9 & 90.5 & 81.4 & 65.6 \\
\quad Maltese & 100.1 & 96.7 & 91.1 & 79.4 & 54.2 & 27.3 & 99.5 & 97.9 & 95.3 & 90.4 & 80.0 & 59.3 & 100.4 & 97.7 & 94.2 & 88.4 & 80.4 & 55.4 \\
\bottomrule
\end{tabular}
\caption{Retention (\%) at $r{=}7..2$ for Qwen3 under \topkred, \globalalpha, and \tokenalpha. Averaged across Belebele and Translation. Per-language mean across available tasks, then mean across languages within tier. Qwen3 is restricted to its 73 supported languages. Part 2: tiers T2--T1 and overall mean.}
\label{tab:retention_beltrans_qwen3_b}
\end{table*}

\begin{table*}[t]
\centering
\footnotesize
\setlength{\tabcolsep}{1.4pt}
\begin{tabular}{lcccccccccccccccccc}
\toprule
 & \multicolumn{18}{c}{\textbf{Qwen3.5}} \\
\midrule
 & \multicolumn{6}{c}{Standard} & \multicolumn{6}{c}{Global $\alpha$} & \multicolumn{6}{c}{Token $\alpha$} \\
\cmidrule(lr){2-7} \cmidrule(lr){8-13} \cmidrule(lr){14-19}
\textbf{Tier/Language} & Ret$_7$ & Ret$_6$ & Ret$_5$ & Ret$_4$ & Ret$_3$ & Ret$_2$ & Ret$_7$ & Ret$_6$ & Ret$_5$ & Ret$_4$ & Ret$_3$ & Ret$_2$ & Ret$_7$ & Ret$_6$ & Ret$_5$ & Ret$_4$ & Ret$_3$ & Ret$_2$ \\
\midrule
\textbf{T5} & 99.7 & 99.4 & 97.8 & 94.3 & 84.0 & 54.2 & 100.1 & 100.1 & 100.1 & 99.8 & 99.1 & 96.6 & 100.0 & 100.1 & 100.0 & 99.9 & 99.3 & 97.1 \\
\quad English & 99.7 & 99.0 & 98.8 & 97.4 & 90.0 & 65.4 & 99.9 & 99.4 & 100.0 & 99.9 & 99.7 & 99.1 & 100.1 & 99.7 & 100.0 & 99.9 & 99.3 & 98.6 \\
\quad German & 99.9 & 99.5 & 98.4 & 94.6 & 83.5 & 53.1 & 100.2 & 100.2 & 100.4 & 99.8 & 98.8 & 96.8 & 99.8 & 100.1 & 99.9 & 100.1 & 99.3 & 97.6 \\
\quad French & 99.5 & 99.7 & 98.8 & 96.8 & 87.1 & 59.1 & 99.5 & 100.0 & 100.0 & 100.0 & 99.7 & 97.8 & 100.0 & 99.9 & 100.4 & 100.2 & 99.6 & 97.8 \\
\quad Arabic & 99.2 & 98.2 & 94.7 & 91.0 & 77.9 & 45.9 & 100.1 & 99.8 & 99.3 & 99.6 & 99.4 & 95.7 & 99.8 & 99.3 & 99.2 & 99.1 & 99.4 & 94.8 \\
\bottomrule
\end{tabular}
\caption{Retention (\%) at $r{=}7..2$ for Qwen3.5 under \topkred, \globalalpha, and \tokenalpha. Averaged across Belebele and Translation. Per-language mean across available tasks, then mean across languages within tier. Part 1: tiers T5--T3.}
\label{tab:retention_beltrans_qwen35_a}
\end{table*}

\begin{table*}[t]
\centering
\footnotesize
\setlength{\tabcolsep}{1.4pt}
\begin{tabular}{lcccccccccccccccccc}
\toprule
 & \multicolumn{18}{c}{\textbf{Qwen3.5}} \\
\midrule
 & \multicolumn{6}{c}{Standard} & \multicolumn{6}{c}{Global $\alpha$} & \multicolumn{6}{c}{Token $\alpha$} \\
\cmidrule(lr){2-7} \cmidrule(lr){8-13} \cmidrule(lr){14-19}
\textbf{Tier/Language} & Ret$_7$ & Ret$_6$ & Ret$_5$ & Ret$_4$ & Ret$_3$ & Ret$_2$ & Ret$_7$ & Ret$_6$ & Ret$_5$ & Ret$_4$ & Ret$_3$ & Ret$_2$ & Ret$_7$ & Ret$_6$ & Ret$_5$ & Ret$_4$ & Ret$_3$ & Ret$_2$ \\
\midrule
\textbf{T2} & 99.6 & 98.3 & 95.7 & 90.3 & 74.7 & 39.1 & 99.8 & 99.7 & 98.7 & 97.6 & 94.6 & 85.7 & 99.8 & 99.4 & 98.9 & 97.9 & 95.4 & 87.6 \\
\quad Maltese & 100.0 & 98.7 & 98.0 & 94.8 & 81.0 & 39.8 & 99.6 & 100.5 & 99.6 & 98.9 & 97.4 & 90.6 & 99.7 & 99.9 & 99.7 & 99.0 & 97.5 & 92.8 \\
\quad Swahili & 99.1 & 98.4 & 95.8 & 91.5 & 79.2 & 41.6 & 100.4 & 99.5 & 99.2 & 98.1 & 96.6 & 89.3 & 100.2 & 99.3 & 99.1 & 97.6 & 96.7 & 90.9 \\
\quad Icelandic & 100.3 & 98.8 & 98.8 & 94.2 & 82.3 & 40.1 & 101.1 & 100.5 & 100.3 & 99.9 & 97.7 & 92.3 & 100.5 & 100.3 & 100.9 & 100.0 & 98.5 & 94.4 \\
\quad Marathi & 99.7 & 98.7 & 97.8 & 94.2 & 81.4 & 41.8 & 100.6 & 100.0 & 100.3 & 99.5 & 97.1 & 92.1 & 100.3 & 99.9 & 100.0 & 99.0 & 96.7 & 92.3 \\
\bottomrule
\end{tabular}
\caption{Retention (\%) at $r{=}7..2$ for Qwen3.5 under \topkred, \globalalpha, and \tokenalpha. Averaged across Belebele and Translation. Per-language mean across available tasks, then mean across languages within tier. Part 2: tiers T2--T1 and overall mean.}
\label{tab:retention_beltrans_qwen35_b}
\end{table*}

\begin{table*}[t]
\centering
\small
\setlength{\tabcolsep}{7pt}
\begin{tabular}{lcccccccccccc}
\toprule
 & \multicolumn{12}{c}{\textbf{Gemma4}} \\
\midrule
 & \multicolumn{6}{c}{Standard} & \multicolumn{6}{c}{Global $\alpha$} \\
\cmidrule(lr){2-7} \cmidrule(lr){8-13}
\textbf{Tier/Language} & Ret$_7$ & Ret$_6$ & Ret$_5$ & Ret$_4$ & Ret$_3$ & Ret$_2$ & Ret$_7$ & Ret$_6$ & Ret$_5$ & Ret$_4$ & Ret$_3$ & Ret$_2$ \\
\midrule
\textbf{T5} & 99.7 & 99.2 & 98.0 & 96.2 & 91.0 & 72.4 & 99.7 & 99.2 & 98.0 & 96.2 & 91.6 & 74.5 \\
\quad English & 99.9 & 98.8 & 97.6 & 95.6 & 91.3 & 72.1 & 99.9 & 98.8 & 97.6 & 96.3 & 91.9 & 76.5 \\
\quad French & 99.4 & 99.3 & 97.2 & 96.1 & 93.7 & 76.4 & 99.4 & 99.3 & 97.8 & 96.2 & 93.3 & 77.7 \\
\quad German & 99.3 & 98.8 & 97.9 & 96.5 & 92.5 & 74.3 & 99.3 & 98.8 & 98.1 & 97.0 & 93.3 & 75.8 \\
\quad Arabic & 99.7 & 99.3 & 97.0 & 95.8 & 87.6 & 65.8 & 99.7 & 99.3 & 96.8 & 95.4 & 89.1 & 68.2 \\
\bottomrule
\end{tabular}
\caption{Retention (\%) at $r{=}7..2$ for Gemma4 under \topkred and \globalalpha. Averaged across Belebele and Translation. Per-language mean across available tasks, then mean across languages within tier. Part 1: tiers T5--T3.}
\label{tab:retention_beltrans_gemma4_a}
\end{table*}

\begin{table*}[t]
\centering
\small
\setlength{\tabcolsep}{6pt}
\begin{tabular}{lcccccccccccc}
\toprule
 & \multicolumn{12}{c}{\textbf{Gemma4}} \\
\midrule
 & \multicolumn{6}{c}{Standard} & \multicolumn{6}{c}{Global $\alpha$} \\
\cmidrule(lr){2-7} \cmidrule(lr){8-13}
\textbf{Tier/Language} & Ret$_7$ & Ret$_6$ & Ret$_5$ & Ret$_4$ & Ret$_3$ & Ret$_2$ & Ret$_7$ & Ret$_6$ & Ret$_5$ & Ret$_4$ & Ret$_3$ & Ret$_2$ \\
\midrule
\textbf{T2} & 99.5 & 98.2 & 96.2 & 91.6 & 83.6 & 59.8 & 99.5 & 98.2 & 96.8 & 92.8 & 84.8 & 63.8 \\
\quad Maltese & 99.2 & 99.0 & 97.0 & 93.3 & 85.5 & 62.7 & 99.2 & 99.0 & 96.2 & 93.5 & 87.7 & 66.2 \\
\quad Swahili & 99.5 & 98.2 & 96.5 & 93.3 & 86.7 & 65.0 & 99.5 & 98.2 & 97.0 & 94.2 & 85.7 & 68.5 \\
\quad Icelandic & 98.8 & 97.1 & 96.8 & 94.3 & 89.3 & 68.8 & 98.8 & 97.1 & 96.3 & 94.2 & 88.8 & 71.2 \\
\quad Marathi & 100.3 & 99.3 & 98.5 & 95.6 & 87.8 & 58.1 & 100.3 & 99.3 & 99.4 & 96.4 & 88.2 & 66.8 \\
\bottomrule
\end{tabular}
\caption{Retention (\%) at $r{=}7..2$ for Gemma4 under \topkred and \globalalpha. Averaged across Belebele and Translation. Per-language mean across available tasks, then mean across languages within tier. Part 2: tiers T2--T1 and overall mean.}
\label{tab:retention_beltrans_gemma4_b}
\end{table*}

\begin{table*}[t]
\section{Detailed Results: Belebele}
\centering
\scriptsize
\setlength{\tabcolsep}{2pt}
\begin{tabular}{lccccccccccccccccccccc}
\toprule
 & \multicolumn{21}{c}{\textbf{Qwen3 -- Belebele}} \\
\midrule
 & \multicolumn{7}{c}{Standard} & \multicolumn{7}{c}{Global $\alpha$} & \multicolumn{7}{c}{Token $\alpha$} \\
\cmidrule(lr){2-8} \cmidrule(lr){9-15} \cmidrule(lr){16-22}
\textbf{Tier/Language} & $r{=}8$ & $r{=}4$ & Ret$_4$ & $r{=}3$ & Ret$_3$ & $r{=}2$ & Ret$_2$ & $r{=}8$ & $r{=}4$ & Ret$_4$ & $r{=}3$ & Ret$_3$ & $r{=}2$ & Ret$_2$ & $r{=}8$ & $r{=}4$ & Ret$_4$ & $r{=}3$ & Ret$_3$ & $r{=}2$ & Ret$_2$ \\
\midrule
\textbf{T5} & 89.1 & 79.4 & 89.1 & 57.0 & 63.8 & 25.3 & 28.4 & 89.1 & 86.7 & 97.3 & 84.9 & 95.2 & 74.4 & 83.4 & 89.1 & 86.8 & 97.4 & 84.7 & 95.1 & 77.3 & 86.7 \\
\quad English & 91.8 & 85.9 & 93.6 & 67.1 & 73.1 & 26.2 & 28.6 & 91.8 & 89.6 & 97.6 & 89.4 & 97.5 & 83.3 & 90.8 & 91.8 & 90.3 & 98.4 & 89.4 & 97.5 & 86.0 & 93.7 \\
\quad French & 90.6 & 77.8 & 85.9 & 57.6 & 63.6 & 25.1 & 27.7 & 90.6 & 89.1 & 98.4 & 87.1 & 96.2 & 74.8 & 82.6 & 90.6 & 89.6 & 98.9 & 86.4 & 95.5 & 78.6 & 86.7 \\
\quad German & 90.1 & 80.7 & 89.5 & 59.4 & 66.0 & 24.7 & 27.4 & 90.1 & 87.1 & 96.7 & 86.1 & 95.6 & 74.0 & 82.1 & 90.1 & 86.6 & 96.1 & 84.4 & 93.7 & 77.0 & 85.5 \\
\quad Chinese (S.) & 89.7 & 81.0 & 90.3 & 63.0 & 70.3 & 26.3 & 29.4 & 89.7 & 87.0 & 97.0 & 85.4 & 95.3 & 77.4 & 86.4 & 89.7 & 86.6 & 96.5 & 85.3 & 95.2 & 80.1 & 89.3 \\
\bottomrule
\end{tabular}
\caption{Performance (\%) and retention (Ret$_r$) at $r{=}k{=}8$ and $r{\in}\{4,3,2\}$ for Qwen3 on Belebele under \topkred, \globalalpha, and \tokenalpha. Per-language mean within tier. Qwen3 is restricted to its 73 supported languages. Part 1: tiers T5--T3.}
\label{tab:retention_methods_qwen3_belebele_a}
\end{table*}

\begin{table*}[t]
\centering
\scriptsize
\setlength{\tabcolsep}{2pt}
\begin{tabular}{lccccccccccccccccccccc}
\toprule
 & \multicolumn{21}{c}{\textbf{Qwen3 -- Belebele}} \\
\midrule
 & \multicolumn{7}{c}{Standard} & \multicolumn{7}{c}{Global $\alpha$} & \multicolumn{7}{c}{Token $\alpha$} \\
\cmidrule(lr){2-8} \cmidrule(lr){9-15} \cmidrule(lr){16-22}
\textbf{Tier/Language} & $r{=}8$ & $r{=}4$ & Ret$_4$ & $r{=}3$ & Ret$_3$ & $r{=}2$ & Ret$_2$ & $r{=}8$ & $r{=}4$ & Ret$_4$ & $r{=}3$ & Ret$_3$ & $r{=}2$ & Ret$_2$ & $r{=}8$ & $r{=}4$ & Ret$_4$ & $r{=}3$ & Ret$_3$ & $r{=}2$ & Ret$_2$ \\
\midrule
\textbf{T2} & 68.0 & 49.2 & 72.3 & 32.8 & 48.7 & 25.1 & 37.3 & 68.0 & 58.8 & 86.2 & 52.5 & 76.8 & 38.0 & 55.9 & 68.0 & 57.8 & 84.8 & 51.7 & 75.7 & 39.4 & 57.8 \\
\quad Icelandic & 77.7 & 59.1 & 76.1 & 35.2 & 45.4 & 25.7 & 33.0 & 77.7 & 70.1 & 90.3 & 62.3 & 80.3 & 43.2 & 55.7 & 77.7 & 68.3 & 88.0 & 58.9 & 75.8 & 46.1 & 59.4 \\
\quad Marathi & 77.2 & 56.2 & 72.8 & 33.9 & 43.9 & 26.8 & 34.7 & 77.2 & 68.9 & 89.2 & 62.6 & 81.0 & 44.2 & 57.3 & 77.2 & 66.8 & 86.5 & 61.8 & 80.0 & 46.6 & 60.3 \\
\quad Punjabi & 73.3 & 49.6 & 67.6 & 33.2 & 45.3 & 24.2 & 33.0 & 73.3 & 64.7 & 88.2 & 61.7 & 84.1 & 41.6 & 56.7 & 73.3 & 62.1 & 84.7 & 57.2 & 78.0 & 43.0 & 58.6 \\
\quad Lao & 65.7 & 48.2 & 73.4 & 28.9 & 44.0 & 23.4 & 35.7 & 65.7 & 55.7 & 84.8 & 49.1 & 74.8 & 34.8 & 53.0 & 65.7 & 55.8 & 84.9 & 51.0 & 77.7 & 35.2 & 53.6 \\
\bottomrule
\end{tabular}
\caption{Performance (\%) and retention (Ret$_r$) at $r{=}k{=}8$ and $r{\in}\{4,3,2\}$ for Qwen3 on Belebele under \topkred, \globalalpha, and \tokenalpha. Per-language mean within tier. Qwen3 is restricted to its 73 supported languages. Part 2: tiers T2--T1 and overall mean.}
\label{tab:retention_methods_qwen3_belebele_b}
\end{table*}

\begin{table*}[t]
\centering
\scriptsize
\setlength{\tabcolsep}{2pt}
\begin{tabular}{lccccccccccccccccccccc}
\toprule
 & \multicolumn{21}{c}{\textbf{Qwen3.5 -- Belebele}} \\
\midrule
 & \multicolumn{7}{c}{Standard} & \multicolumn{7}{c}{Global $\alpha$} & \multicolumn{7}{c}{Token $\alpha$} \\
\cmidrule(lr){2-8} \cmidrule(lr){9-15} \cmidrule(lr){16-22}
\textbf{Tier/Language} & $r{=}8$ & $r{=}4$ & Ret$_4$ & $r{=}3$ & Ret$_3$ & $r{=}2$ & Ret$_2$ & $r{=}8$ & $r{=}4$ & Ret$_4$ & $r{=}3$ & Ret$_3$ & $r{=}2$ & Ret$_2$ & $r{=}8$ & $r{=}4$ & Ret$_4$ & $r{=}3$ & Ret$_3$ & $r{=}2$ & Ret$_2$ \\
\midrule
\textbf{T5} & 91.5 & 86.7 & 94.7 & 78.0 & 85.3 & 51.8 & 56.6 & 91.5 & 91.4 & 99.9 & 90.9 & 99.4 & 89.1 & 97.4 & 91.5 & 91.4 & 100.0 & 91.1 & 99.6 & 88.8 & 97.1 \\
\quad English & 95.4 & 93.0 & 97.4 & 85.9 & 90.0 & 62.4 & 65.4 & 95.4 & 95.3 & 99.9 & 95.1 & 99.7 & 94.6 & 99.1 & 95.4 & 95.3 & 99.9 & 94.8 & 99.3 & 94.1 & 98.6 \\
\quad French & 92.1 & 88.4 & 96.0 & 81.3 & 88.3 & 50.8 & 55.1 & 92.1 & 92.2 & 100.1 & 92.3 & 100.2 & 90.2 & 97.9 & 92.1 & 92.7 & 100.6 & 92.8 & 100.7 & 90.3 & 98.1 \\
\quad Spanish & 91.9 & 87.0 & 94.7 & 76.1 & 82.8 & 48.9 & 53.2 & 91.9 & 91.2 & 99.3 & 91.4 & 99.5 & 89.6 & 97.5 & 91.9 & 91.8 & 99.9 & 90.3 & 98.3 & 89.0 & 96.9 \\
\quad German & 91.8 & 86.9 & 94.7 & 77.8 & 84.7 & 50.0 & 54.5 & 91.8 & 91.8 & 100.0 & 91.0 & 99.2 & 89.0 & 97.0 & 91.8 & 92.2 & 100.5 & 91.8 & 100.0 & 89.6 & 97.6 \\
\bottomrule
\end{tabular}
\caption{Performance (\%) and retention (Ret$_r$) at $r{=}k{=}8$ and $r{\in}\{4,3,2\}$ for Qwen3.5 on Belebele under \topkred, \globalalpha, and \tokenalpha. Per-language mean within tier. Part 1: tiers T5--T3.}
\label{tab:retention_methods_qwen35_belebele_a}
\end{table*}

\begin{table*}[t]
\centering
\scriptsize
\setlength{\tabcolsep}{2pt}
\begin{tabular}{lccccccccccccccccccccc}
\toprule
 & \multicolumn{21}{c}{\textbf{Qwen3.5 -- Belebele}} \\
\midrule
 & \multicolumn{7}{c}{Standard} & \multicolumn{7}{c}{Global $\alpha$} & \multicolumn{7}{c}{Token $\alpha$} \\
\cmidrule(lr){2-8} \cmidrule(lr){9-15} \cmidrule(lr){16-22}
\textbf{Tier/Language} & $r{=}8$ & $r{=}4$ & Ret$_4$ & $r{=}3$ & Ret$_3$ & $r{=}2$ & Ret$_2$ & $r{=}8$ & $r{=}4$ & Ret$_4$ & $r{=}3$ & Ret$_3$ & $r{=}2$ & Ret$_2$ & $r{=}8$ & $r{=}4$ & Ret$_4$ & $r{=}3$ & Ret$_3$ & $r{=}2$ & Ret$_2$ \\
\midrule
\textbf{T2} & 73.6 & 65.9 & 89.1 & 54.1 & 73.0 & 31.7 & 43.7 & 73.6 & 71.9 & 97.4 & 69.3 & 93.6 & 62.4 & 84.1 & 73.6 & 72.1 & 97.6 & 70.0 & 94.8 & 63.6 & 85.7 \\
\quad Maltese & 87.9 & 80.7 & 91.8 & 68.6 & 78.0 & 35.2 & 40.1 & 87.9 & 85.7 & 97.5 & 83.4 & 94.9 & 75.1 & 85.5 & 87.9 & 86.3 & 98.2 & 84.0 & 95.6 & 78.2 & 89.0 \\
\quad Swahili & 87.0 & 78.2 & 89.9 & 67.1 & 77.1 & 37.7 & 43.3 & 87.0 & 84.0 & 96.6 & 82.7 & 95.0 & 76.2 & 87.6 & 87.0 & 84.8 & 97.4 & 82.8 & 95.1 & 77.9 & 89.5 \\
\quad Icelandic & 85.8 & 82.4 & 96.1 & 69.8 & 81.3 & 34.6 & 40.3 & 85.8 & 86.4 & 100.8 & 84.8 & 98.8 & 79.4 & 92.6 & 85.8 & 86.6 & 100.9 & 85.8 & 100.0 & 80.9 & 94.3 \\
\quad Marathi & 84.6 & 79.3 & 93.8 & 70.3 & 83.2 & 37.8 & 44.7 & 84.6 & 84.2 & 99.6 & 81.4 & 96.3 & 77.3 & 91.5 & 84.6 & 83.7 & 98.9 & 81.4 & 96.3 & 76.8 & 90.8 \\
\bottomrule
\end{tabular}
\caption{Performance (\%) and retention (Ret$_r$) at $r{=}k{=}8$ and $r{\in}\{4,3,2\}$ for Qwen3.5 on Belebele under \topkred, \globalalpha, and \tokenalpha. Per-language mean within tier. Part 2: tiers T2--T1 and overall mean.}
\label{tab:retention_methods_qwen35_belebele_b}
\end{table*}

\begin{table*}[t]
\centering
\footnotesize
\setlength{\tabcolsep}{5pt}
\begin{tabular}{lcccccccccccccc}
\toprule
 & \multicolumn{14}{c}{\textbf{Gemma4 -- Belebele}} \\
\midrule
 & \multicolumn{7}{c}{Standard} & \multicolumn{7}{c}{Global $\alpha$} \\
\cmidrule(lr){2-8} \cmidrule(lr){9-15}
\textbf{Tier/Language} & $r{=}8$ & $r{=}4$ & Ret$_4$ & $r{=}3$ & Ret$_3$ & $r{=}2$ & Ret$_2$ & $r{=}8$ & $r{=}4$ & Ret$_4$ & $r{=}3$ & Ret$_3$ & $r{=}2$ & Ret$_2$ \\
\midrule
\textbf{T5} & 82.7 & 77.4 & 93.6 & 70.3 & 84.9 & 48.1 & 57.9 & 82.7 & 77.4 & 93.5 & 71.2 & 85.9 & 49.4 & 59.5 \\
\quad English & 89.3 & 85.4 & 95.6 & 81.6 & 91.3 & 64.4 & 72.1 & 89.3 & 86.0 & 96.3 & 82.1 & 91.9 & 68.3 & 76.5 \\
\quad French & 85.9 & 79.7 & 92.8 & 75.6 & 88.0 & 51.2 & 59.6 & 85.9 & 79.9 & 93.0 & 76.1 & 88.6 & 51.8 & 60.3 \\
\quad Chinese (S.) & 83.1 & 77.2 & 92.9 & 68.1 & 82.0 & 44.9 & 54.0 & 83.1 & 77.4 & 93.2 & 68.1 & 82.0 & 43.4 & 52.3 \\
\quad German & 82.9 & 77.4 & 93.4 & 70.9 & 85.5 & 46.6 & 56.2 & 82.9 & 78.2 & 94.4 & 72.4 & 87.4 & 48.1 & 58.0 \\
\bottomrule
\end{tabular}
\caption{Performance (\%) and retention (Ret$_r$) at $r{=}k{=}8$ and $r{\in}\{4,3,2\}$ for Gemma4 on Belebele under \topkred and \globalalpha. Per-language mean within tier. Part 1: tiers T5--T3.}
\label{tab:retention_methods_gemma4_belebele_a}
\end{table*}

\begin{table*}[t]
\centering
\footnotesize
\setlength{\tabcolsep}{5pt}
\begin{tabular}{lcccccccccccccc}
\toprule
 & \multicolumn{14}{c}{\textbf{Gemma4 -- Belebele}} \\
\midrule
 & \multicolumn{7}{c}{Standard} & \multicolumn{7}{c}{Global $\alpha$} \\
\cmidrule(lr){2-8} \cmidrule(lr){9-15}
\textbf{Tier/Language} & $r{=}8$ & $r{=}4$ & Ret$_4$ & $r{=}3$ & Ret$_3$ & $r{=}2$ & Ret$_2$ & $r{=}8$ & $r{=}4$ & Ret$_4$ & $r{=}3$ & Ret$_3$ & $r{=}2$ & Ret$_2$ \\
\midrule
\textbf{T2} & 61.2 & 53.2 & 86.9 & 46.6 & 76.1 & 30.6 & 51.4 & 61.2 & 54.2 & 88.6 & 47.6 & 78.1 & 32.1 & 53.4 \\
\quad Icelandic & 76.7 & 68.7 & 89.6 & 63.0 & 82.2 & 38.7 & 50.4 & 76.7 & 68.3 & 89.1 & 62.7 & 81.7 & 41.4 & 54.1 \\
\quad Swahili & 76.3 & 68.1 & 89.2 & 60.2 & 78.9 & 36.6 & 47.9 & 76.3 & 69.3 & 90.8 & 60.0 & 78.6 & 39.8 & 52.1 \\
\quad Maltese & 75.9 & 66.6 & 87.7 & 55.7 & 73.4 & 35.2 & 46.4 & 75.9 & 66.6 & 87.7 & 58.7 & 77.3 & 38.8 & 51.1 \\
\quad Marathi & 72.8 & 67.0 & 92.1 & 59.3 & 81.5 & 37.4 & 51.5 & 72.8 & 68.3 & 93.9 & 59.0 & 81.1 & 40.7 & 55.9 \\
\bottomrule
\end{tabular}
\caption{Performance (\%) and retention (Ret$_r$) at $r{=}k{=}8$ and $r{\in}\{4,3,2\}$ for Gemma4 on Belebele under \topkred and \globalalpha. Per-language mean within tier. Part 2: tiers T2--T1 and overall mean.}
\label{tab:retention_methods_gemma4_belebele_b}
\end{table*}

\begin{table*}[t]
\section{Detailed Results: GlobalMMLU}
\centering
\scriptsize
\setlength{\tabcolsep}{2pt}
\begin{tabular}{lccccccccccccccccccccc}
\toprule
 & \multicolumn{21}{c}{\textbf{Qwen3 -- GlobalMMLU}} \\
\midrule
 & \multicolumn{7}{c}{Standard} & \multicolumn{7}{c}{Global $\alpha$} & \multicolumn{7}{c}{Token $\alpha$} \\
\cmidrule(lr){2-8} \cmidrule(lr){9-15} \cmidrule(lr){16-22}
\textbf{Tier/Language} & $r{=}8$ & $r{=}4$ & Ret$_4$ & $r{=}3$ & Ret$_3$ & $r{=}2$ & Ret$_2$ & $r{=}8$ & $r{=}4$ & Ret$_4$ & $r{=}3$ & Ret$_3$ & $r{=}2$ & Ret$_2$ & $r{=}8$ & $r{=}4$ & Ret$_4$ & $r{=}3$ & Ret$_3$ & $r{=}2$ & Ret$_2$ \\
\midrule
\textbf{T5} & 70.4 & 62.9 & 89.4 & 50.5 & 71.7 & 27.0 & 38.4 & 70.4 & 67.4 & 95.7 & 64.2 & 91.1 & 54.6 & 77.3 & 70.4 & 67.5 & 95.9 & 64.1 & 91.1 & 53.5 & 75.8 \\
\quad English & 77.0 & 69.4 & 90.1 & 58.2 & 75.6 & 30.2 & 39.1 & 77.0 & 74.1 & 96.2 & 71.4 & 92.6 & 64.7 & 84.0 & 77.0 & 74.5 & 96.7 & 71.4 & 92.7 & 65.2 & 84.6 \\
\quad Chinese (S.) & 72.4 & 64.7 & 89.3 & 54.5 & 75.3 & 30.8 & 42.5 & 72.4 & 69.1 & 95.4 & 66.4 & 91.7 & 58.9 & 81.3 & 72.4 & 69.2 & 95.6 & 66.3 & 91.7 & 55.9 & 77.3 \\
\quad French & 71.6 & 63.0 & 88.0 & 48.1 & 67.3 & 25.8 & 36.0 & 71.6 & 68.7 & 96.0 & 65.6 & 91.7 & 53.6 & 74.9 & 71.6 & 68.4 & 95.6 & 65.3 & 91.3 & 52.9 & 74.0 \\
\quad German & 69.4 & 63.5 & 91.5 & 50.4 & 72.7 & 25.1 & 36.1 & 69.4 & 67.0 & 96.6 & 63.6 & 91.7 & 53.9 & 77.7 & 69.4 & 67.3 & 97.0 & 63.7 & 91.8 & 52.7 & 76.0 \\
\bottomrule
\end{tabular}
\caption{Performance (\%) and retention (Ret$_r$) at $r{=}k{=}8$ and $r{\in}\{4,3,2\}$ for Qwen3 on GlobalMMLU under \topkred, \globalalpha, and \tokenalpha. Per-language mean within tier. Qwen3 is restricted to its 73 supported languages.}
\label{tab:retention_methods_qwen3_mmlu}
\end{table*}

\begin{table*}[t]
\centering
\scriptsize
\setlength{\tabcolsep}{2pt}
\begin{tabular}{lccccccccccccccccccccc}
\toprule
 & \multicolumn{21}{c}{\textbf{Qwen3.5 -- GlobalMMLU}} \\
\midrule
 & \multicolumn{7}{c}{Standard} & \multicolumn{7}{c}{Global $\alpha$} & \multicolumn{7}{c}{Token $\alpha$} \\
\cmidrule(lr){2-8} \cmidrule(lr){9-15} \cmidrule(lr){16-22}
\textbf{Tier/Language} & $r{=}8$ & $r{=}4$ & Ret$_4$ & $r{=}3$ & Ret$_3$ & $r{=}2$ & Ret$_2$ & $r{=}8$ & $r{=}4$ & Ret$_4$ & $r{=}3$ & Ret$_3$ & $r{=}2$ & Ret$_2$ & $r{=}8$ & $r{=}4$ & Ret$_4$ & $r{=}3$ & Ret$_3$ & $r{=}2$ & Ret$_2$ \\
\midrule
\textbf{T5} & 78.2 & 74.2 & 94.9 & 69.0 & 88.3 & 52.0 & 66.4 & 78.2 & 76.6 & 98.0 & 75.0 & 95.9 & 71.3 & 91.2 & 78.2 & 76.5 & 97.8 & 75.1 & 96.0 & 70.8 & 90.5 \\
\quad English & 83.1 & 79.9 & 96.2 & 76.6 & 92.2 & 64.6 & 77.8 & 83.1 & 82.2 & 99.0 & 81.0 & 97.5 & 78.6 & 94.6 & 83.1 & 81.9 & 98.6 & 81.2 & 97.7 & 78.3 & 94.3 \\
\quad French & 78.8 & 75.1 & 95.4 & 69.0 & 87.6 & 47.8 & 60.7 & 78.8 & 77.3 & 98.1 & 76.1 & 96.6 & 72.3 & 91.8 & 78.8 & 77.3 & 98.2 & 76.3 & 96.8 & 71.9 & 91.4 \\
\quad German & 78.4 & 73.2 & 93.4 & 68.3 & 87.1 & 53.6 & 68.3 & 78.4 & 76.5 & 97.5 & 74.3 & 94.8 & 69.9 & 89.1 & 78.4 & 76.2 & 97.2 & 74.3 & 94.7 & 69.7 & 88.8 \\
\quad Chinese (S.) & 77.6 & 74.0 & 95.3 & 69.3 & 89.3 & 54.3 & 70.0 & 77.6 & 76.4 & 98.5 & 75.1 & 96.8 & 72.6 & 93.6 & 77.6 & 76.0 & 98.0 & 74.8 & 96.4 & 71.8 & 92.5 \\
\bottomrule
\end{tabular}
\caption{Performance (\%) and retention (Ret$_r$) at $r{=}k{=}8$ and $r{\in}\{4,3,2\}$ for Qwen3.5 on GlobalMMLU under \topkred, \globalalpha, and \tokenalpha. Per-language mean within tier.}
\label{tab:retention_methods_qwen35_mmlu}
\end{table*}

\begin{table*}[t]
\centering
\footnotesize
\setlength{\tabcolsep}{5pt}
\begin{tabular}{lcccccccccccccc}
\toprule
 & \multicolumn{14}{c}{\textbf{Gemma4 -- GlobalMMLU}} \\
\midrule
 & \multicolumn{7}{c}{Standard} & \multicolumn{7}{c}{Global $\alpha$} \\
\cmidrule(lr){2-8} \cmidrule(lr){9-15}
\textbf{Tier/Language} & $r{=}8$ & $r{=}4$ & Ret$_4$ & $r{=}3$ & Ret$_3$ & $r{=}2$ & Ret$_2$ & $r{=}8$ & $r{=}4$ & Ret$_4$ & $r{=}3$ & Ret$_3$ & $r{=}2$ & Ret$_2$ \\
\midrule
\textbf{T5} & 67.2 & 62.6 & 93.1 & 57.4 & 85.4 & 43.5 & 64.5 & 67.2 & 62.8 & 93.5 & 57.9 & 86.2 & 45.5 & 67.6 \\
\quad English & 73.1 & 69.7 & 95.3 & 65.6 & 89.7 & 54.5 & 74.5 & 73.1 & 69.7 & 95.4 & 65.3 & 89.3 & 55.3 & 75.7 \\
\quad French & 68.6 & 64.1 & 93.5 & 58.4 & 85.2 & 44.0 & 64.1 & 68.6 & 64.5 & 94.1 & 59.2 & 86.3 & 46.2 & 67.4 \\
\quad German & 67.5 & 62.4 & 92.5 & 57.8 & 85.7 & 42.9 & 63.5 & 67.5 & 62.8 & 93.0 & 58.3 & 86.4 & 44.7 & 66.3 \\
\quad Chinese (S.) & 65.9 & 60.7 & 92.1 & 55.8 & 84.6 & 42.0 & 63.6 & 65.9 & 61.4 & 93.1 & 56.5 & 85.7 & 44.0 & 66.7 \\
\bottomrule
\end{tabular}
\caption{Performance (\%) and retention (Ret$_r$) at $r{=}k{=}8$ and $r{\in}\{4,3,2\}$ for Gemma4 on GlobalMMLU under \topkred and \globalalpha. Per-language mean within tier.}
\label{tab:retention_methods_gemma4_mmlu}
\end{table*}

\begin{table*}[t]
\section{Detailed Results: XCOPA}
\centering
\scriptsize
\setlength{\tabcolsep}{2pt}
\begin{tabular}{lccccccccccccccccccccc}
\toprule
 & \multicolumn{21}{c}{\textbf{Qwen3 -- XCOPA}} \\
\midrule
 & \multicolumn{7}{c}{Standard} & \multicolumn{7}{c}{Global $\alpha$} & \multicolumn{7}{c}{Token $\alpha$} \\
\cmidrule(lr){2-8} \cmidrule(lr){9-15} \cmidrule(lr){16-22}
\textbf{Tier/Language} & $r{=}8$ & $r{=}4$ & Ret$_4$ & $r{=}3$ & Ret$_3$ & $r{=}2$ & Ret$_2$ & $r{=}8$ & $r{=}4$ & Ret$_4$ & $r{=}3$ & Ret$_3$ & $r{=}2$ & Ret$_2$ & $r{=}8$ & $r{=}4$ & Ret$_4$ & $r{=}3$ & Ret$_3$ & $r{=}2$ & Ret$_2$ \\
\midrule
\textbf{T5} & 79.6 & 75.6 & 95.0 & 69.0 & 86.7 & 55.4 & 69.6 & 79.6 & 77.0 & 96.7 & 74.0 & 93.0 & 67.8 & 85.2 & 79.6 & 76.8 & 96.5 & 77.0 & 96.7 & 68.0 & 85.4 \\
\quad Chinese (S.) & 79.6 & 75.6 & 95.0 & 69.0 & 86.7 & 55.4 & 69.6 & 79.6 & 77.0 & 96.7 & 74.0 & 93.0 & 67.8 & 85.2 & 79.6 & 76.8 & 96.5 & 77.0 & 96.7 & 68.0 & 85.4 \\
\textbf{T4} & 75.9 & 71.9 & 94.9 & 63.7 & 83.9 & 54.7 & 72.3 & 75.9 & 72.7 & 95.7 & 68.8 & 90.6 & 62.3 & 82.2 & 75.9 & 72.0 & 94.8 & 68.5 & 90.2 & 61.9 & 81.5 \\
\quad Italian & 79.6 & 73.8 & 92.7 & 67.4 & 84.7 & 54.0 & 67.8 & 79.6 & 76.6 & 96.2 & 72.8 & 91.5 & 64.8 & 81.4 & 79.6 & 75.6 & 95.0 & 72.4 & 91.0 & 65.4 & 82.2 \\
\quad Vietnamese & 78.6 & 73.4 & 93.4 & 65.6 & 83.5 & 55.2 & 70.2 & 78.6 & 74.6 & 94.9 & 71.2 & 90.6 & 63.6 & 80.9 & 78.6 & 75.0 & 95.4 & 70.4 & 89.6 & 64.2 & 81.7 \\
\bottomrule
\end{tabular}
\caption{Performance (\%) and retention (Ret$_r$) at $r{=}k{=}8$ and $r{\in}\{4,3,2\}$ for Qwen3 on XCOPA under \topkred, \globalalpha, and \tokenalpha. Per-language mean within tier. Qwen3 is restricted to its 73 supported languages.}
\label{tab:retention_methods_qwen3_xcopa}
\end{table*}

\begin{table*}[t]
\centering
\scriptsize
\setlength{\tabcolsep}{2pt}
\begin{tabular}{lccccccccccccccccccccc}
\toprule
 & \multicolumn{21}{c}{\textbf{Qwen3.5 -- XCOPA}} \\
\midrule
 & \multicolumn{7}{c}{Standard} & \multicolumn{7}{c}{Global $\alpha$} & \multicolumn{7}{c}{Token $\alpha$} \\
\cmidrule(lr){2-8} \cmidrule(lr){9-15} \cmidrule(lr){16-22}
\textbf{Tier/Language} & $r{=}8$ & $r{=}4$ & Ret$_4$ & $r{=}3$ & Ret$_3$ & $r{=}2$ & Ret$_2$ & $r{=}8$ & $r{=}4$ & Ret$_4$ & $r{=}3$ & Ret$_3$ & $r{=}2$ & Ret$_2$ & $r{=}8$ & $r{=}4$ & Ret$_4$ & $r{=}3$ & Ret$_3$ & $r{=}2$ & Ret$_2$ \\
\midrule
\textbf{T5} & 83.0 & 81.2 & 97.8 & 78.8 & 94.9 & 72.0 & 86.7 & 83.0 & 82.8 & 99.8 & 82.8 & 99.8 & 79.6 & 95.9 & 83.0 & 83.0 & 100.0 & 84.0 & 101.2 & 79.6 & 95.9 \\
\quad Chinese (S.) & 83.0 & 81.2 & 97.8 & 78.8 & 94.9 & 72.0 & 86.7 & 83.0 & 82.8 & 99.8 & 82.8 & 99.8 & 79.6 & 95.9 & 83.0 & 83.0 & 100.0 & 84.0 & 101.2 & 79.6 & 95.9 \\
\textbf{T4} & 79.6 & 77.7 & 97.7 & 73.7 & 92.5 & 64.5 & 81.0 & 79.6 & 78.3 & 98.3 & 75.9 & 95.4 & 72.4 & 90.8 & 79.6 & 77.7 & 97.5 & 75.0 & 94.1 & 71.3 & 89.5 \\
\quad Vietnamese & 83.2 & 81.2 & 97.6 & 78.4 & 94.2 & 67.8 & 81.5 & 83.2 & 82.0 & 98.6 & 79.2 & 95.2 & 79.6 & 95.7 & 83.2 & 80.8 & 97.1 & 80.0 & 96.2 & 77.4 & 93.0 \\
\quad Italian & 82.0 & 79.8 & 97.3 & 75.6 & 92.2 & 64.8 & 79.0 & 82.0 & 82.0 & 100.0 & 78.4 & 95.6 & 73.6 & 89.8 & 82.0 & 81.8 & 99.8 & 78.0 & 95.1 & 73.6 & 89.8 \\
\bottomrule
\end{tabular}
\caption{Performance (\%) and retention (Ret$_r$) at $r{=}k{=}8$ and $r{\in}\{4,3,2\}$ for Qwen3.5 on XCOPA under \topkred, \globalalpha, and \tokenalpha. Per-language mean within tier.}
\label{tab:retention_methods_qwen35_xcopa}
\end{table*}

\begin{table*}[t]
\centering
\footnotesize
\setlength{\tabcolsep}{5pt}
\begin{tabular}{lcccccccccccccc}
\toprule
 & \multicolumn{14}{c}{\textbf{Gemma4 -- XCOPA}} \\
\midrule
 & \multicolumn{7}{c}{Standard} & \multicolumn{7}{c}{Global $\alpha$} \\
\cmidrule(lr){2-8} \cmidrule(lr){9-15}
\textbf{Tier/Language} & $r{=}8$ & $r{=}4$ & Ret$_4$ & $r{=}3$ & Ret$_3$ & $r{=}2$ & Ret$_2$ & $r{=}8$ & $r{=}4$ & Ret$_4$ & $r{=}3$ & Ret$_3$ & $r{=}2$ & Ret$_2$ \\
\midrule
\textbf{T5} & 83.2 & 82.8 & 99.5 & 81.6 & 98.1 & 73.6 & 88.5 & 83.2 & 82.0 & 98.6 & 82.0 & 98.6 & 76.2 & 91.6 \\
\quad Chinese (S.) & 83.2 & 82.8 & 99.5 & 81.6 & 98.1 & 73.6 & 88.5 & 83.2 & 82.0 & 98.6 & 82.0 & 98.6 & 76.2 & 91.6 \\
\textbf{T4} & 82.0 & 80.0 & 97.6 & 78.0 & 95.1 & 71.3 & 87.0 & 82.0 & 80.3 & 97.9 & 77.9 & 95.1 & 70.6 & 86.2 \\
\quad Italian & 85.0 & 82.8 & 97.4 & 80.0 & 94.1 & 71.6 & 84.2 & 85.0 & 82.2 & 96.7 & 79.2 & 93.2 & 69.6 & 81.9 \\
\quad Vietnamese & 84.2 & 81.0 & 96.2 & 80.4 & 95.5 & 74.4 & 88.4 & 84.2 & 83.2 & 98.8 & 79.8 & 94.8 & 74.4 & 88.4 \\
\bottomrule
\end{tabular}
\caption{Performance (\%) and retention (Ret$_r$) at $r{=}k{=}8$ and $r{\in}\{4,3,2\}$ for Gemma4 on XCOPA under \topkred and \globalalpha. Per-language mean within tier.}
\label{tab:retention_methods_gemma4_xcopa}
\end{table*}

\begin{table*}[t]
\section{Detailed Results: XStoryCloze}
\centering
\scriptsize
\setlength{\tabcolsep}{2pt}
\begin{tabular}{lccccccccccccccccccccc}
\toprule
 & \multicolumn{21}{c}{\textbf{Qwen3 -- XStoryCloze}} \\
\midrule
 & \multicolumn{7}{c}{Standard} & \multicolumn{7}{c}{Global $\alpha$} & \multicolumn{7}{c}{Token $\alpha$} \\
\cmidrule(lr){2-8} \cmidrule(lr){9-15} \cmidrule(lr){16-22}
\textbf{Tier/Language} & $r{=}8$ & $r{=}4$ & Ret$_4$ & $r{=}3$ & Ret$_3$ & $r{=}2$ & Ret$_2$ & $r{=}8$ & $r{=}4$ & Ret$_4$ & $r{=}3$ & Ret$_3$ & $r{=}2$ & Ret$_2$ & $r{=}8$ & $r{=}4$ & Ret$_4$ & $r{=}3$ & Ret$_3$ & $r{=}2$ & Ret$_2$ \\
\midrule
\textbf{T5} & 71.1 & 67.1 & 94.3 & 62.0 & 87.2 & 52.2 & 73.5 & 71.1 & 68.2 & 95.8 & 66.3 & 93.2 & 61.4 & 86.2 & 71.1 & 68.6 & 96.5 & 66.0 & 92.8 & 60.5 & 84.9 \\
\quad English & 79.4 & 75.5 & 95.1 & 69.8 & 87.8 & 58.3 & 73.4 & 79.4 & 76.6 & 96.4 & 74.7 & 94.1 & 70.4 & 88.6 & 79.4 & 77.4 & 97.5 & 74.3 & 93.6 & 70.3 & 88.5 \\
\quad Spanish & 71.5 & 67.4 & 94.2 & 61.2 & 85.6 & 51.0 & 71.3 & 71.5 & 68.4 & 95.6 & 67.0 & 93.7 & 60.8 & 84.9 & 71.5 & 69.0 & 96.4 & 66.4 & 92.9 & 59.8 & 83.5 \\
\quad Chinese (S.) & 70.9 & 65.4 & 92.2 & 60.2 & 84.9 & 50.4 & 71.0 & 70.9 & 68.3 & 96.3 & 65.9 & 92.9 & 61.2 & 86.3 & 70.9 & 68.0 & 95.8 & 65.5 & 92.4 & 60.4 & 85.1 \\
\quad Arabic & 62.5 & 60.0 & 96.0 & 56.7 & 90.6 & 48.9 & 78.2 & 62.5 & 59.4 & 95.0 & 57.6 & 92.2 & 53.3 & 85.2 & 62.5 & 60.2 & 96.3 & 57.7 & 92.3 & 51.5 & 82.3 \\
\bottomrule
\end{tabular}
\caption{Performance (\%) and retention (Ret$_r$) at $r{=}k{=}8$ and $r{\in}\{4,3,2\}$ for Qwen3 on XStoryCloze under \topkred, \globalalpha, and \tokenalpha. Per-language mean within tier. Qwen3 is restricted to its 73 supported languages.}
\label{tab:retention_methods_qwen3_xstorycloze}
\end{table*}

\begin{table*}[t]
\centering
\scriptsize
\setlength{\tabcolsep}{2pt}
\begin{tabular}{lccccccccccccccccccccc}
\toprule
 & \multicolumn{21}{c}{\textbf{Qwen3.5 -- XStoryCloze}} \\
\midrule
 & \multicolumn{7}{c}{Standard} & \multicolumn{7}{c}{Global $\alpha$} & \multicolumn{7}{c}{Token $\alpha$} \\
\cmidrule(lr){2-8} \cmidrule(lr){9-15} \cmidrule(lr){16-22}
\textbf{Tier/Language} & $r{=}8$ & $r{=}4$ & Ret$_4$ & $r{=}3$ & Ret$_3$ & $r{=}2$ & Ret$_2$ & $r{=}8$ & $r{=}4$ & Ret$_4$ & $r{=}3$ & Ret$_3$ & $r{=}2$ & Ret$_2$ & $r{=}8$ & $r{=}4$ & Ret$_4$ & $r{=}3$ & Ret$_3$ & $r{=}2$ & Ret$_2$ \\
\midrule
\textbf{T5} & 73.2 & 70.2 & 95.9 & 67.0 & 91.5 & 59.5 & 81.3 & 73.2 & 71.8 & 98.1 & 70.8 & 96.6 & 67.8 & 92.5 & 73.2 & 71.6 & 97.8 & 70.7 & 96.5 & 68.0 & 92.8 \\
\quad English & 79.6 & 77.2 & 97.0 & 73.9 & 92.9 & 67.2 & 84.4 & 79.6 & 79.2 & 99.4 & 78.6 & 98.8 & 76.4 & 95.9 & 79.6 & 79.0 & 99.3 & 78.6 & 98.7 & 77.1 & 96.8 \\
\quad Spanish & 74.7 & 70.5 & 94.5 & 65.7 & 87.9 & 57.0 & 76.3 & 74.7 & 73.3 & 98.1 & 71.1 & 95.3 & 67.0 & 89.8 & 74.7 & 71.9 & 96.4 & 71.2 & 95.4 & 66.9 & 89.6 \\
\quad Arabic & 69.6 & 67.2 & 96.6 & 64.6 & 92.8 & 54.7 & 78.6 & 69.6 & 67.4 & 96.8 & 66.4 & 95.3 & 62.5 & 89.8 & 69.6 & 67.5 & 97.0 & 66.2 & 95.2 & 63.0 & 90.5 \\
\quad Chinese (S.) & 69.0 & 65.9 & 95.5 & 63.8 & 92.4 & 59.2 & 85.7 & 69.0 & 67.6 & 97.9 & 67.0 & 97.0 & 65.3 & 94.6 & 69.0 & 68.0 & 98.6 & 66.9 & 96.9 & 65.1 & 94.2 \\
\bottomrule
\end{tabular}
\caption{Performance (\%) and retention (Ret$_r$) at $r{=}k{=}8$ and $r{\in}\{4,3,2\}$ for Qwen3.5 on XStoryCloze under \topkred, \globalalpha, and \tokenalpha. Per-language mean within tier.}
\label{tab:retention_methods_qwen35_xstorycloze}
\end{table*}

\begin{table*}[t]
\centering
\footnotesize
\setlength{\tabcolsep}{5pt}
\begin{tabular}{lcccccccccccccc}
\toprule
 & \multicolumn{14}{c}{\textbf{Gemma4 -- XStoryCloze}} \\
\midrule
 & \multicolumn{7}{c}{Standard} & \multicolumn{7}{c}{Global $\alpha$} \\
\cmidrule(lr){2-8} \cmidrule(lr){9-15}
\textbf{Tier/Language} & $r{=}8$ & $r{=}4$ & Ret$_4$ & $r{=}3$ & Ret$_3$ & $r{=}2$ & Ret$_2$ & $r{=}8$ & $r{=}4$ & Ret$_4$ & $r{=}3$ & Ret$_3$ & $r{=}2$ & Ret$_2$ \\
\midrule
\textbf{T5} & 77.0 & 74.7 & 97.0 & 72.1 & 93.7 & 65.0 & 84.4 & 77.0 & 75.0 & 97.5 & 72.3 & 93.9 & 65.6 & 85.2 \\
\quad English & 84.2 & 82.3 & 97.7 & 79.8 & 94.8 & 73.5 & 87.3 & 84.2 & 82.7 & 98.3 & 80.1 & 95.2 & 73.4 & 87.2 \\
\quad Spanish & 78.9 & 76.1 & 96.5 & 73.1 & 92.7 & 66.6 & 84.4 & 78.9 & 76.0 & 96.4 & 73.5 & 93.1 & 66.8 & 84.7 \\
\quad Chinese (S.) & 73.3 & 71.3 & 97.2 & 68.3 & 93.1 & 59.6 & 81.3 & 73.3 & 71.9 & 98.1 & 68.0 & 92.8 & 61.4 & 83.7 \\
\quad Arabic & 71.5 & 69.2 & 96.8 & 67.2 & 94.0 & 60.4 & 84.5 & 71.5 & 69.4 & 97.1 & 67.4 & 94.4 & 61.0 & 85.3 \\
\bottomrule
\end{tabular}
\caption{Performance (\%) and retention (Ret$_r$) at $r{=}k{=}8$ and $r{\in}\{4,3,2\}$ for Gemma4 on XStoryCloze under \topkred and \globalalpha. Per-language mean within tier.}
\label{tab:retention_methods_gemma4_xstorycloze}
\end{table*}

\begin{table*}[t]
\section{Detailed Results: Translation}
\centering
\scriptsize
\setlength{\tabcolsep}{2pt}
\begin{tabular}{lccccccccccccccccccccc}
\toprule
 & \multicolumn{21}{c}{\textbf{Qwen3 -- Translation}} \\
\midrule
 & \multicolumn{7}{c}{Standard} & \multicolumn{7}{c}{Global $\alpha$} & \multicolumn{7}{c}{Token $\alpha$} \\
\cmidrule(lr){2-8} \cmidrule(lr){9-15} \cmidrule(lr){16-22}
\textbf{Tier/Language} & $r{=}8$ & $r{=}4$ & Ret$_4$ & $r{=}3$ & Ret$_3$ & $r{=}2$ & Ret$_2$ & $r{=}8$ & $r{=}4$ & Ret$_4$ & $r{=}3$ & Ret$_3$ & $r{=}2$ & Ret$_2$ & $r{=}8$ & $r{=}4$ & Ret$_4$ & $r{=}3$ & Ret$_3$ & $r{=}2$ & Ret$_2$ \\
\midrule
\textbf{T5} & 63.6 & 60.2 & 94.5 & 50.9 & 79.9 & 12.4 & 19.5 & 63.6 & 62.7 & 98.5 & 61.4 & 96.4 & 56.7 & 89.0 & 63.6 & 62.6 & 98.3 & 61.2 & 96.1 & 56.6 & 88.8 \\
\quad French & 68.1 & 66.2 & 97.2 & 59.7 & 87.6 & 16.7 & 24.5 & 68.1 & 67.7 & 99.4 & 67.2 & 98.7 & 63.3 & 93.0 & 68.1 & 67.9 & 99.7 & 66.9 & 98.2 & 64.0 & 93.9 \\
\quad German & 68.1 & 65.1 & 95.6 & 56.3 & 82.6 & 12.5 & 18.3 & 68.1 & 67.5 & 99.1 & 66.8 & 98.0 & 61.8 & 90.7 & 68.1 & 67.3 & 98.8 & 66.5 & 97.7 & 61.3 & 90.0 \\
\quad Arabic & 66.6 & 61.7 & 92.5 & 46.1 & 69.2 & 10.6 & 15.8 & 66.6 & 64.3 & 96.5 & 63.0 & 94.5 & 55.1 & 82.7 & 66.6 & 65.0 & 97.6 & 62.9 & 94.4 & 56.4 & 84.6 \\
\quad Spanish & 61.5 & 58.9 & 95.8 & 52.9 & 86.0 & 13.4 & 21.8 & 61.5 & 60.9 & 99.0 & 58.9 & 95.8 & 56.7 & 92.3 & 61.5 & 60.2 & 98.0 & 59.1 & 96.2 & 56.0 & 91.2 \\
\bottomrule
\end{tabular}
\caption{Performance (\%) and retention (Ret$_r$) at $r{=}k{=}8$ and $r{\in}\{4,3,2\}$ for Qwen3 on Translation under \topkred, \globalalpha, and \tokenalpha. Per-language mean within tier. Qwen3 is restricted to its 73 supported languages. Part 1: tiers T5--T3.}
\label{tab:retention_methods_qwen3_translation_a}
\end{table*}

\begin{table*}[t]
\centering
\scriptsize
\setlength{\tabcolsep}{2pt}
\begin{tabular}{lccccccccccccccccccccc}
\toprule
 & \multicolumn{21}{c}{\textbf{Qwen3 -- Translation}} \\
\midrule
 & \multicolumn{7}{c}{Standard} & \multicolumn{7}{c}{Global $\alpha$} & \multicolumn{7}{c}{Token $\alpha$} \\
\cmidrule(lr){2-8} \cmidrule(lr){9-15} \cmidrule(lr){16-22}
\textbf{Tier/Language} & $r{=}8$ & $r{=}4$ & Ret$_4$ & $r{=}3$ & Ret$_3$ & $r{=}2$ & Ret$_2$ & $r{=}8$ & $r{=}4$ & Ret$_4$ & $r{=}3$ & Ret$_3$ & $r{=}2$ & Ret$_2$ & $r{=}8$ & $r{=}4$ & Ret$_4$ & $r{=}3$ & Ret$_3$ & $r{=}2$ & Ret$_2$ \\
\midrule
\textbf{T2} & 56.8 & 48.2 & 84.9 & 31.7 & 55.7 & 9.6 & 17.1 & 56.8 & 53.3 & 93.8 & 49.2 & 86.6 & 34.2 & 60.0 & 56.8 & 53.0 & 93.4 & 48.9 & 86.0 & 32.8 & 57.7 \\
\quad Maltese & 62.5 & 53.8 & 86.1 & 35.6 & 56.9 & 10.5 & 16.8 & 62.5 & 59.0 & 94.4 & 54.2 & 86.7 & 38.1 & 60.9 & 62.5 & 57.6 & 92.2 & 53.5 & 85.6 & 34.9 & 55.8 \\
\quad Punjabi & 61.6 & 51.6 & 83.7 & 35.1 & 57.0 & 9.1 & 14.7 & 61.6 & 59.2 & 96.1 & 54.1 & 87.7 & 39.2 & 63.6 & 61.6 & 58.7 & 95.2 & 54.9 & 89.1 & 32.1 & 52.1 \\
\quad Marathi & 60.2 & 53.5 & 88.8 & 37.2 & 61.8 & 10.1 & 16.8 & 60.2 & 57.0 & 94.7 & 53.5 & 88.8 & 39.5 & 65.6 & 60.2 & 57.6 & 95.7 & 52.8 & 87.6 & 36.9 & 61.3 \\
\quad Lao & 56.6 & 47.4 & 83.8 & 26.2 & 46.3 & 4.0 & 7.0 & 56.6 & 53.2 & 94.1 & 50.3 & 88.9 & 31.2 & 55.2 & 56.6 & 53.4 & 94.5 & 49.5 & 87.4 & 32.2 & 56.9 \\
\bottomrule
\end{tabular}
\caption{Performance (\%) and retention (Ret$_r$) at $r{=}k{=}8$ and $r{\in}\{4,3,2\}$ for Qwen3 on Translation under \topkred, \globalalpha, and \tokenalpha. Per-language mean within tier. Qwen3 is restricted to its 73 supported languages. Part 2: tiers T2--T1 and overall mean.}
\label{tab:retention_methods_qwen3_translation_b}
\end{table*}

\begin{table*}[t]
\centering
\scriptsize
\setlength{\tabcolsep}{2pt}
\begin{tabular}{lccccccccccccccccccccc}
\toprule
 & \multicolumn{21}{c}{\textbf{Qwen3.5 -- Translation}} \\
\midrule
 & \multicolumn{7}{c}{Standard} & \multicolumn{7}{c}{Global $\alpha$} & \multicolumn{7}{c}{Token $\alpha$} \\
\cmidrule(lr){2-8} \cmidrule(lr){9-15} \cmidrule(lr){16-22}
\textbf{Tier/Language} & $r{=}8$ & $r{=}4$ & Ret$_4$ & $r{=}3$ & Ret$_3$ & $r{=}2$ & Ret$_2$ & $r{=}8$ & $r{=}4$ & Ret$_4$ & $r{=}3$ & Ret$_3$ & $r{=}2$ & Ret$_2$ & $r{=}8$ & $r{=}4$ & Ret$_4$ & $r{=}3$ & Ret$_3$ & $r{=}2$ & Ret$_2$ \\
\midrule
\textbf{T5} & 63.6 & 59.4 & 93.3 & 51.9 & 81.6 & 31.7 & 49.7 & 63.6 & 63.3 & 99.5 & 62.7 & 98.6 & 60.6 & 95.2 & 63.6 & 63.4 & 99.7 & 63.0 & 99.0 & 61.5 & 96.7 \\
\quad German & 69.5 & 65.6 & 94.4 & 57.2 & 82.3 & 36.0 & 51.7 & 69.5 & 69.2 & 99.6 & 68.5 & 98.5 & 67.2 & 96.6 & 69.5 & 69.3 & 99.8 & 68.6 & 98.7 & 67.8 & 97.6 \\
\quad French & 68.4 & 66.7 & 97.5 & 58.8 & 85.9 & 43.1 & 63.1 & 68.4 & 68.4 & 100.0 & 67.9 & 99.3 & 66.7 & 97.6 & 68.4 & 68.3 & 99.8 & 67.3 & 98.5 & 66.6 & 97.4 \\
\quad Arabic & 66.8 & 63.2 & 94.6 & 51.9 & 77.7 & 26.1 & 39.0 & 66.8 & 66.1 & 98.9 & 66.3 & 99.1 & 64.2 & 96.0 & 66.8 & 66.5 & 99.6 & 66.2 & 99.0 & 63.7 & 95.3 \\
\quad Spanish & 60.2 & 58.9 & 97.8 & 55.6 & 92.4 & 34.3 & 57.0 & 60.2 & 60.3 & 100.2 & 60.1 & 99.8 & 59.7 & 99.2 & 60.2 & 60.3 & 100.2 & 60.2 & 100.0 & 59.7 & 99.1 \\
\bottomrule
\end{tabular}
\caption{Performance (\%) and retention (Ret$_r$) at $r{=}k{=}8$ and $r{\in}\{4,3,2\}$ for Qwen3.5 on Translation under \topkred, \globalalpha, and \tokenalpha. Per-language mean within tier. Part 1: tiers T5--T3.}
\label{tab:retention_methods_qwen35_translation_a}
\end{table*}

\begin{table*}[t]
\centering
\scriptsize
\setlength{\tabcolsep}{2pt}
\begin{tabular}{lccccccccccccccccccccc}
\toprule
 & \multicolumn{21}{c}{\textbf{Qwen3.5 -- Translation}} \\
\midrule
 & \multicolumn{7}{c}{Standard} & \multicolumn{7}{c}{Global $\alpha$} & \multicolumn{7}{c}{Token $\alpha$} \\
\cmidrule(lr){2-8} \cmidrule(lr){9-15} \cmidrule(lr){16-22}
\textbf{Tier/Language} & $r{=}8$ & $r{=}4$ & Ret$_4$ & $r{=}3$ & Ret$_3$ & $r{=}2$ & Ret$_2$ & $r{=}8$ & $r{=}4$ & Ret$_4$ & $r{=}3$ & Ret$_3$ & $r{=}2$ & Ret$_2$ & $r{=}8$ & $r{=}4$ & Ret$_4$ & $r{=}3$ & Ret$_3$ & $r{=}2$ & Ret$_2$ \\
\midrule
\textbf{T2} & 56.0 & 51.4 & 91.5 & 43.2 & 76.5 & 19.5 & 34.4 & 56.0 & 55.0 & 97.8 & 53.7 & 95.5 & 49.3 & 87.2 & 56.0 & 55.1 & 98.2 & 54.0 & 96.0 & 50.6 & 89.5 \\
\quad Maltese & 74.7 & 73.0 & 97.7 & 62.8 & 84.1 & 29.6 & 39.6 & 74.7 & 75.0 & 100.4 & 74.6 & 99.9 & 71.6 & 95.8 & 74.7 & 74.5 & 99.8 & 74.3 & 99.4 & 72.1 & 96.6 \\
\quad Swahili & 64.6 & 60.1 & 93.0 & 52.5 & 81.2 & 25.8 & 40.0 & 64.6 & 64.5 & 99.7 & 63.4 & 98.1 & 58.8 & 91.0 & 64.6 & 63.2 & 97.8 & 63.5 & 98.3 & 59.6 & 92.3 \\
\quad Punjabi & 62.4 & 60.2 & 96.5 & 53.7 & 86.1 & 18.8 & 30.2 & 62.4 & 62.1 & 99.6 & 61.6 & 98.7 & 57.9 & 92.8 & 62.4 & 62.4 & 100.0 & 61.4 & 98.5 & 58.5 & 93.8 \\
\quad Haitian Creole & 61.6 & 57.1 & 92.6 & 49.2 & 79.9 & 25.5 & 41.4 & 61.6 & 61.7 & 100.1 & 60.2 & 97.8 & 56.9 & 92.4 & 61.6 & 60.8 & 98.6 & 60.6 & 98.3 & 56.5 & 91.8 \\
\bottomrule
\end{tabular}
\caption{Performance (\%) and retention (Ret$_r$) at $r{=}k{=}8$ and $r{\in}\{4,3,2\}$ for Qwen3.5 on Translation under \topkred, \globalalpha, and \tokenalpha. Per-language mean within tier. Part 2: tiers T2--T1 and overall mean.}
\label{tab:retention_methods_qwen35_translation_b}
\end{table*}

\begin{table*}[t]
\centering
\footnotesize
\setlength{\tabcolsep}{5pt}
\begin{tabular}{lcccccccccccccc}
\toprule
 & \multicolumn{14}{c}{\textbf{Gemma4 -- Translation}} \\
\midrule
 & \multicolumn{7}{c}{Standard} & \multicolumn{7}{c}{Global $\alpha$} \\
\cmidrule(lr){2-8} \cmidrule(lr){9-15}
\textbf{Tier/Language} & $r{=}8$ & $r{=}4$ & Ret$_4$ & $r{=}3$ & Ret$_3$ & $r{=}2$ & Ret$_2$ & $r{=}8$ & $r{=}4$ & Ret$_4$ & $r{=}3$ & Ret$_3$ & $r{=}2$ & Ret$_2$ \\
\midrule
\textbf{T5} & 64.7 & 64.3 & 99.3 & 63.5 & 98.0 & 57.9 & 89.4 & 64.7 & 64.4 & 99.4 & 63.5 & 98.1 & 59.3 & 91.7 \\
\quad French & 69.8 & 69.4 & 99.5 & 69.4 & 99.4 & 65.1 & 93.2 & 69.8 & 69.5 & 99.5 & 68.5 & 98.0 & 66.4 & 95.1 \\
\quad German & 69.4 & 69.0 & 99.5 & 69.0 & 99.5 & 64.1 & 92.4 & 69.4 & 69.1 & 99.6 & 68.8 & 99.2 & 65.0 & 93.6 \\
\quad Arabic & 68.5 & 68.2 & 99.4 & 66.7 & 97.2 & 59.2 & 86.3 & 68.5 & 68.5 & 100.0 & 67.5 & 98.4 & 58.9 & 86.0 \\
\quad Spanish & 60.8 & 60.9 & 100.0 & 59.2 & 97.4 & 55.1 & 90.6 & 60.8 & 60.6 & 99.6 & 60.1 & 98.8 & 57.3 & 94.2 \\
\bottomrule
\end{tabular}
\caption{Performance (\%) and retention (Ret$_r$) at $r{=}k{=}8$ and $r{\in}\{4,3,2\}$ for Gemma4 on Translation under \topkred and \globalalpha. Per-language mean within tier. Part 1: tiers T5--T3.}
\label{tab:retention_methods_gemma4_translation_a}
\end{table*}

\begin{table*}[t]
\centering
\footnotesize
\setlength{\tabcolsep}{5pt}
\begin{tabular}{lcccccccccccccc}
\toprule
 & \multicolumn{14}{c}{\textbf{Gemma4 -- Translation}} \\
\midrule
 & \multicolumn{7}{c}{Standard} & \multicolumn{7}{c}{Global $\alpha$} \\
\cmidrule(lr){2-8} \cmidrule(lr){9-15}
\textbf{Tier/Language} & $r{=}8$ & $r{=}4$ & Ret$_4$ & $r{=}3$ & Ret$_3$ & $r{=}2$ & Ret$_2$ & $r{=}8$ & $r{=}4$ & Ret$_4$ & $r{=}3$ & Ret$_3$ & $r{=}2$ & Ret$_2$ \\
\midrule
\textbf{T2} & 58.4 & 56.5 & 96.3 & 53.7 & 91.1 & 40.7 & 68.3 & 58.4 & 56.8 & 97.0 & 53.9 & 91.5 & 44.1 & 74.2 \\
\quad Maltese & 78.0 & 77.2 & 98.9 & 76.2 & 97.7 & 61.6 & 79.0 & 78.0 & 77.6 & 99.4 & 76.5 & 98.1 & 63.5 & 81.3 \\
\quad Swahili & 68.3 & 66.5 & 97.3 & 64.6 & 94.6 & 56.1 & 82.2 & 68.3 & 66.7 & 97.6 & 63.3 & 92.7 & 58.0 & 85.0 \\
\quad Punjabi & 65.1 & 63.1 & 97.0 & 60.4 & 92.8 & 44.5 & 68.5 & 65.1 & 63.3 & 97.3 & 61.8 & 94.9 & 48.2 & 74.1 \\
\quad Haitian Creole & 63.6 & 62.0 & 97.5 & 60.0 & 94.3 & 48.3 & 76.0 & 63.6 & 62.1 & 97.6 & 60.0 & 94.3 & 52.1 & 81.9 \\
\bottomrule
\end{tabular}
\caption{Performance (\%) and retention (Ret$_r$) at $r{=}k{=}8$ and $r{\in}\{4,3,2\}$ for Gemma4 on Translation under \topkred and \globalalpha. Per-language mean within tier. Part 2: tiers T2--T1 and overall mean.}
\label{tab:retention_methods_gemma4_translation_b}
\end{table*}

\end{document}